\documentclass[11pt]{article}

\usepackage[preprint]{acl}

\usepackage{times}
\usepackage{latexsym}
\usepackage{booktabs}
\usepackage{array}
\usepackage{tabularx}
\usepackage[T1]{fontenc}
\usepackage[utf8]{inputenc}
\usepackage{microtype}
\usepackage{inconsolata}
\usepackage{graphicx}
\usepackage{url}
\usepackage[ruled,vlined,linesnumbered]{algorithm2e}
\usepackage{amsmath}
\usepackage{amssymb}
\usepackage{multirow}
\usepackage{colortbl}
\usepackage[most]{tcolorbox}

\title{QRPE: Taming Quantization Errors via Quantization-guided Relative Prompt Evolution}

\author{
 \textbf{Haiyang Xiao},
 \textbf{Weiqing Li},
 \textbf{Guohua Liu},
 \textbf{Yuewei Zhang\textsuperscript{$\dag$}}
\\
 Alibaba Cloud Computing
\\
   \texttt{\{xiaohaiyang.xhy, liyou.zyw\}@alibaba-inc.com}
}

\begin{document}
\maketitle
\def\thefootnote{$\dag$}\footnotetext{Corresponding author.}
\def\thefootnote{\arabic{footnote}}
\begin{abstract}
Post-training quantization (PTQ) is crucial for efficient LLM deployment but often suffers from activation outliers, leading to significant accuracy degradation. Traditional calibration methods rely on static datasets, which may fail to capture the model's most quantization-sensitive features.
In this work, we propose Quantization-guided Relative Prompt Evolution (QRPE), a training-free framework that synthesizes calibration data by optimizing prompts based on quantization feedback. Instead of relying on ground-truth labels, QRPE leverages a relative comparison mechanism: it generates a group of candidate outputs, evaluates their quantization robustness by using quantization loss as a reward signal, and evolves the generation prompt through natural language feedback to favor "quantization-friendly" patterns.
Experiments across four model families demonstrate the effectiveness of QRPE. On Qwen3-8B, QRPE improves average accuracy by 1.19 points over GPTQ and 0.62 points over FAQ under INT4 quantization across five commonsense reasoning and scientific knowledge benchmarks.
We further show that QRPE generalizes across quantizers with different internal objectives, and that replacing the quantization loss with a random reward underperforms QRPE in every setting we evaluate, supporting the contribution of the reward signal.
\end{abstract}

\section{Introduction}
\label{intro}

Large Language Models (LLMs)~\citep{dettmers2022gpt3int88bitmatrixmultiplication} have demonstrated remarkable capabilities across diverse tasks, ranging from complex reasoning to code generation. However, their massive parameter counts pose significant challenges for deployment, particularly in resource-constrained environments. Post-Training Quantization (PTQ) has emerged as a promising solution to reduce memory footprint and computational cost without the need for extensive retraining. By mapping high-precision weights and activations to lower-bit representations (e.g., INT4), PTQ enables efficient inference on consumer-grade hardware.

Early quantization research identified that extreme activation values (outliers) severely degrade quantization quality. To mitigate this, various techniques have been proposed, including activation-weight scaling (e.g., AWQ~\citep{lin2024awq}, SmoothQuant~\citep{xiao2024smoothquantaccurateefficientposttraining}), rotation-based optimization (e.g., QuaRot~\citep{ashkboos2024quarot}, SpinQuant~\citep{liu2024spinquant}), and outlier-aware mixed precision (e.g., SPQR~\citep{dettmers2024spqr}). While these methods effectively manage outliers algorithmically, their performance also depends on the quality of the calibration dataset. Most existing approaches rely on static generic datasets (e.g., WikiText-2~\citep{merity2016pointerwiki}, C4~\citep{raffel2020exploringc4}), which may exhibit distribution shift and miss task-specific activation patterns triggered by user prompts during actual inference. To address this, recent works like FAQ~\citep{xiao2025faq} proposed generating calibration data directly from the model or its variants. This approach aligns the calibration distribution with the model's intrinsic behavior and has shown promising results in reducing quantization error. 

However, relying solely on the original prompt for calibration data generation, while improving distribution alignment, neglects an underestimated upstream optimization dimension: the prompt itself that drives data generation. Existing generation-based calibration methods typically treat the prompt as a fixed input, implicitly assuming that the original prompt is sufficient to elicit the activation patterns required for effective calibration.

The validity of this assumption merits examination. From the computational mechanism of the Transformer~\citep{transformers}, the semantic content of a prompt directly influences the allocation of attention weights and the routing of feed-forward activations. Prompts with varying semantic complexity can guide the model toward markedly different activation states. Consequently, there may be systematic differences in the quality of calibration signals generated by the original prompt and the optimized prompt—differences that existing generation-based methods have not exploited. Building upon this observation, we ask a central question: Can the quality of model quantization, such as quantization loss, be employed as a guiding signal to refine calibration prompts, thereby achieving improved calibration performance beyond what is attainable solely through the data source?

Motivated by this insight, we propose QRPE (Quantization-guided Relative Prompt Evolution), a training-free upstream framework designed for generation-based post-training quantization (PTQ). The core idea of QRPE is to treat prompt construction as an optimization problem guided by quantization quality. Specifically, QRPE uses quantization feedback to extract semantic advantages and update an Experience Library that guides calibration-data generation. This prompt-level self-improvement leaves model weights and the Refiner's update procedure unchanged. This extraction is \emph{prior-guided and loss-grounded}: a human-specified prior over relevant textual properties (Appendix~\ref{apx:llm-prompts}) is grounded against the loss ranking of concrete best/worst candidates. The entire process requires no additional training and is decoupled from specific quantization algorithms, enabling it to serve as a plug-and-play upstream module that integrates seamlessly with existing quantizers such as GPTQ~\citep{frantar2023gptq} and AWQ~\citep{lin2024awq}. Our contributions are:
\begin{itemize}
    \item We identify that the construction of calibration prompts constitutes an upstream optimization dimension in generation-based post-training quantization (PTQ): existing methods focus on aligning the distribution of the data source, while treating the prompt that drives generation as a fixed input, thus overlooking its direct impact on the quality of calibration signals.
    
    \item We propose QRPE, a training-free upstream framework for generation-based PTQ, which formulates calibration prompt construction as an optimization problem guided by quantization quality. It uses per-layer reconstruction loss as feedback to iteratively evolve calibration prompts, closing the loop between the quantizer's internal error metric and the upstream data-generation process. We instantiate QRPE on two quantizers with different internal objectives, GPTQ and AWQ.

    \item We systematically validate the effectiveness of QRPE across multiple model architectures. Under INT4/8 settings, QRPE improves over standard baselines and existing generation-based calibration methods in most settings, while per-benchmark comparisons are mixed (e.g., achieving an average accuracy of 86.89 on Qwen3-8B, with a +1.19 point improvement over baseline).
\end{itemize}

\section{Related Work}
\label{survey}

\subsection{Post-Training Quantization for LLMs}
Post-Training Quantization (PTQ) aims to reduce the memory footprint and computational cost of pre-trained LLMs without the need for extensive retraining. Early works like BRECQ~\citep{li2021brecq} introduced block-wise reconstruction to minimize quantization error. However, as LLMs scale, the presence of extreme outliers in activations poses a significant challenge for low-bit quantization~\citep{krishnamoorthi2018quantizingdeepconvolutional,nagel2021awhitepaperonneural}. To mitigate outlier-induced errors, recent approaches focus on three main strategies:

\textbf{Rounding Optimization:} Methods like GPTQ~\citep{frantar2023gptq} and FlexRound~\citep{lee2023flexround} utilize Hessian-based information or learnable rounding schemes to optimally map weights to discrete grids. FOEM~\citep{zheng2025foem} further improves this by incorporating first-order gradient information for more accurate error compensation.

\textbf{Outlier Smoothing \& Rotation:} SmoothQuant~\citep{xiao2024smoothquantaccurateefficientposttraining} migrates quantization difficulty from activations to weights through an equivalent transformation, while AWQ~\citep{lin2024awq} uses activation statistics to identify and protect salient weight channels through scaling. QuaRot~\citep{ashkboos2024quarot} and SpinQuant~\citep{liu2024spinquant} use orthogonal matrices to flatten outlier peaks, creating a more quantization-friendly distribution. FPTQuant~\citep{breugel2025fptquant} introduces function-preserving transforms to adjust activation distributions, achieving significant speedups.

\begin{figure*}[t]
\centering
\includegraphics[width=\textwidth]{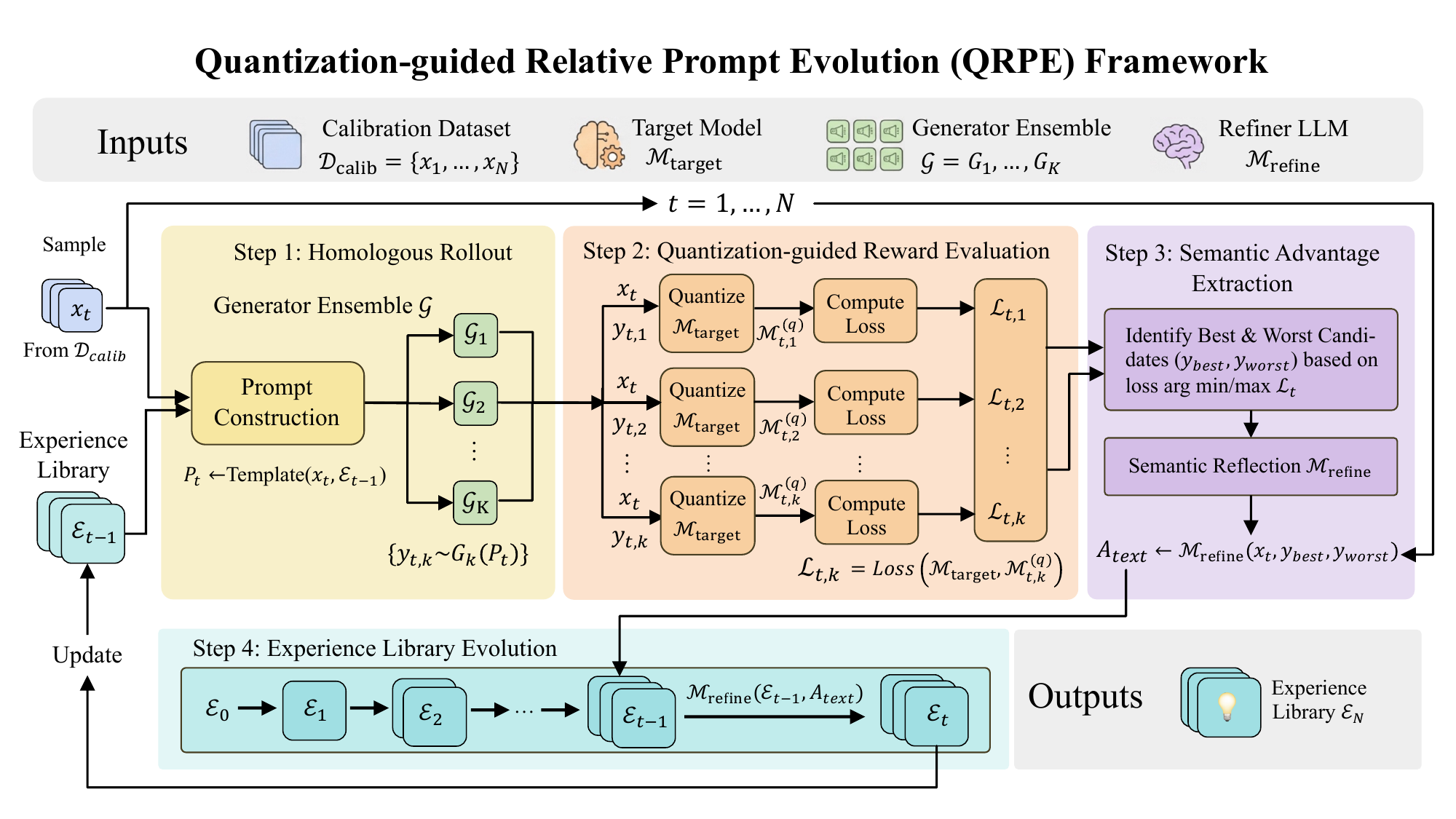}

\caption{Quantization-guided Relative Prompt Evolution (QRPE) framework.}
\label{framework}
\end{figure*}

\textbf{Mixed-Precision \& Sparsity:} SpQR~\citep{dettmers2024spqr} and SqueezeLLM~\citep{kim2024squeezellm} adopt a dense-and-sparse strategy, isolating sensitive outliers in high precision while compressing the majority of parameters to low bits. Similarly, SliM-LLM~\citep{huang2025slimllm} and AMLQ~\citep{ou2024amlq} leverage salience information to allocate bit-widths dynamically.

\subsection{Data-Centric Quantization Calibration}

The quality of calibration data is a bottleneck for PTQ performance. Traditional methods rely on generic corpora, which may not align with the specific activation patterns of the target model. 
Recent research has shifted towards utilizing the model itself for data generation. ZeroQ~\citep{cai2020zeroq} attempted to synthesize distilled data to match batch normalization statistics.
FAQ~\citep{xiao2025faq} is a pioneering work that leverages homologous models (e.g., a larger model from family) to regenerate calibration samples. This promotes distributional alignment and has been shown to significantly reduce quantization error. Similarly, OSTQuant~\citep{hu2025ostquant} optimizes data distribution via learnable transforms, and Fair-GPTQ~\citep{irina2025fair-gptq} generates counterfactual data to mitigate bias during quantization.

\section{Method}
\label{method}

Since direct supervision for calibration-prompt quality is unavailable in our setting, we model prompt construction as a training-free black-box optimization problem guided by quantization feedback. Inspired by training-free GRPO~\citep{cai2025trainingfreegrpo}, QRPE iteratively refines calibration prompts without gradient-based parameter updates. The process consists of four stages, as illustrated in Figure~\ref{framework}: (1) Homologous Rollout, (2) Quantization-guided Reward Evaluation, (3) Semantic Advantage Extraction, and (4) Experience Library Evolution. The detailed procedure is outlined in Algorithm~\ref{alg:qrpe}.

\subsection{Overview and Problem Formulation}

Let $\mathcal{M}_{\text{target}}$ denote the target LLM to be quantized. Our goal is to generate a calibration dataset $\mathcal{D}^*_{\text{quant}}$ that minimizes the quantization error of $\mathcal{M}_{\text{target}}$.
Unlike traditional methods that rely on static datasets $\mathcal{D}_{\text{calib}}$, QRPE dynamically constructs prompts intended to elicit diverse and "quantization-friendly" activations. We maintain an Experience Library $\mathcal{E}_t$, which stores accumulated semantic strategies to guide the generation process. At each iteration $t$, a query $x_t$ is sampled from a seed dataset $\mathcal{D}_{\text{calib}}$ of size N, and concatenated with $\mathcal{E}_{t-1}$ to form an evolved prompt $P_t$. The optimization target is thus $\mathcal{E}$ rather than a dataset: seed queries supply topic coverage only, and every answer in $\mathcal{D}^*_{\text{quant}}$ is synthesized under $\mathcal{E}_N$, not copied from $\mathcal{D}_{\text{calib}}$.

\subsection{Step 1: Homologous Rollout}

The first step aims to generate diverse candidate responses that cover the potential activation space of the target model.
We construct the input prompt $P_t$ using a template function:

\begin{equation}
P_t=Template\left(x_t,\mathcal{E}_{t-1}\right),\mathcal{E}_0=\emptyset.
\label{eq:rollout_1}
\end{equation}

Where $\mathcal{E}_{t-1}$ provides high-level instructions (e.g., "Reason step-by-step", "Consider edge cases") derived from previous candidate comparisons.

To encourage the generated data distribution to align with $\mathcal{M}_{\text{target}}$, we employ a Homologous Generator Ensemble $\mathcal{G} = \{G_1, \dots, G_K\}$. As posited by Homologous Calibration Hypothesis~\citep{xiao2025faq}, models from the same family share similar activation landscapes but possess hierarchical reasoning capabilities. By using stronger homologous models (or the target model itself) as generators, we obtain a set of candidate answers $\mathcal{Y}_t = \{y_{t,1}, \dots, y_{t,K}\}$ with the aim of improving distributional alignment and semantic diversity over a single greedy decoding.

\begin{equation}
y_{t,k} = G_k(P_t),k=1,\dots,K,t=1,\dots,N.
\label{eq:rollout_2}
\end{equation}

\subsection{Step 2: Quantization-guided Reward Evaluation}
\label{sec:3.3,step2}

A core innovation of QRPE is its reward mechanism. Instead of using linguistic metrics (e.g., perplexity or coherence), we directly use Quantization Loss as the reward signal.
For each candidate answer $y_{t,k} \in \mathcal{Y}_t$, we form a temporary calibration sample $S_{t,k} = (x_t, y_{t,k})$. We then perform a "trial quantization" on $\mathcal{M}_{\text{target}}$ using $S_{t,k}$ to obtain a quantized model $\mathcal{M}^{(q)}_{t,k}$. The reward is the reconstruction loss $\mathcal{L}_{t,k}$ returned by the quantizer, aggregated over the quantized linear modules:
\begin{equation}
\mathcal{L}_{t,k} = Loss(\mathcal{M}_{\text{target}}(S_{t,k}), \mathcal{M}^{(q)}_{t,k}(S_{t,k})).
\label{eq:loss}
\end{equation}

This loss (e.g., HW-MSE in Appendix~\ref{apx:quantization-loss}) measures reconstruction error on the candidate calibration sample. For candidates generated from the same query, a lower $\mathcal{L}_{t,k}$ indicates lower reconstruction error and is used as a proxy for calibration utility.

\begin{algorithm}[t]
\SetAlgoLined
\DontPrintSemicolon
\KwIn{Calibration dataset $\mathcal{D}_{\text{calib}}$, Target model $\mathcal{M}_{\text{target}}$, Generator ensemble $\mathcal{G}$, Refiner LLM $\mathcal{M}_{\text{refine}}$, Iterations $N$, Initialize experience library $\mathcal{E}_0 \gets \emptyset$}
\KwOut{Optimized experience library $\mathcal{E}^*$}

\For{$t = 1, 2, \dots, N$}{

    $x_t \sim \mathcal{D}_{\text{calib}}$\;
    
    $P_t \gets \text{Template}(x_t, \mathcal{E}_{t-1})$\;
    
    $Y_t \gets \mathcal{G}(P_t) ,  \{y_{t,1}, \dots, y_{t,K}\} \gets \{G_{1}(P_t), \dots, G_{K}(P_t)\} $\;
    
    \For{$k = 1, \dots, K$}{
        $S_{t,k} \gets (x_t, y_{t,k})$\;

        $\mathcal{M}_{t,k}^{(q)} \gets Quantize(\mathcal{M}_{\text{target}}, S_{t,k})$ \;
        
        $\mathcal{L}_{t,k} \gets \text{Loss}(\mathcal{M}_{\text{target}}, \mathcal{M}_{t,k}^{(q)})$\;
    }

    $ \mathcal{L}_{t} \gets \{ \mathcal{L}_{t,1}, \dots , \mathcal{L}_{t,K} \} $\;
    
    
    $A_{\text{text}} \gets \mathcal{M}_{\text{refine}}(x_t, \mathcal{Y}_t, \mathcal{L}_{t})$\;
    
    $\mathcal{E}_t \gets \mathcal{M}_{\text{refine}}(\mathcal{E}_{t-1}, A_{\text{text}})$\;
    
}
\Return $\mathcal{E}_N$\;
\caption{Quantization-guided Relative Prompt Evolution (QRPE)}
\label{alg:qrpe}
\end{algorithm}

\subsection{Step 3: Semantic Advantage Extraction}
\label{subsec:step-3}

After evaluating all candidates, we identify the Best Candidate $y_{\text{best}}$ (lowest loss) and the Worst Candidate $y_{\text{worst}}$ (highest loss).
Beyond filtering, we seek reusable textual guidance from candidates with different reconstruction losses. We employ a Refiner LLM $\mathcal{M}_{\text{refine}}$ to perform a comparative analysis: 
\begin{equation}
A_{\text{text}} = \mathcal{M}_{\text{refine}}(x_t, \mathcal{Y}_t, \mathcal{L}_{t}).
\label{eq:a_text}
\end{equation}
Here, $A_{\text{text}}$ represents the extracted "Semantic Advantage"—a natural language description of the features (e.g., "used more complex syntax," "included mathematical derivations") that may be associated with lower reconstruction loss. This contrastive approach provides guidance for updating the generation prompt.

\subsection{Step 4: Experience Library Evolution}
\label{subsec:step-4}

The final step is to update the Experience Library. We treat $\mathcal{E}$ as a dynamic knowledge base that evolves over time. The Refiner LLM integrates the newly found advantage $A_{\text{text}}$ into the existing library $\mathcal{E}_{t-1}$.
\begin{equation}
\mathcal{E}_t = \mathcal{M}_{\text{refine}}(\mathcal{E}_{t-1}, A_{\text{text}}).
\label{eq:e_t}
\end{equation}
The update process follows a strict set of maintenance principles: merge similar rules to prevent redundancy, revise existing strategies, add novel insights, delete outdated entries, and maintain brevity. These principles aim to keep $\mathcal{E}_t$ concise and reusable, with at most ten entries. As the loop progresses, $\mathcal{E}_t$ accumulates prompt strategies to guide calibration-data generation. Appendix~\ref{apx:awq-checkpoints} summarizes a recorded run; Appendix~\ref{apx:recorded-awq-update} details one library update.

Upon completion of the loop, the resulting $\mathcal{E}_N$ serves as a prompt (as shown in Appendix~\ref{apx:experience-library-case}) within the FAQ process to guide the model in synthesizing a high-quality calibration dataset $\mathcal{D}^*_{\text{quant}}$, subsequently used for the final model quantization.

\paragraph{Scope of the Plug-and-Play Claim.} QRPE treats the quantizer as a black box that returns a per-layer reconstruction loss as the reward signal. In this work, we instantiate and validate this design with GPTQ~\citep{frantar2023gptq} and AWQ~\citep{lin2024awq}, using each quantizer's own reconstruction loss (Section~\ref{quantizer-generalization}). Extensions to other quantizers require an appropriate scalar feedback interface and remain future work.

\section{Experiments}
\label{experiments}

\subsection{Experimental Setup}

To demonstrate the effectiveness and generalizability of QRPE, we conduct comprehensive evaluations across diverse model architectures and reasoning tasks.
In our main experiments, we adopt five widely-used common sense reasoning and scientific knowledge benchmarks: ARC-Easy/Challenge~\citep{clark2018arc}, HellaSwag~\citep{zellers2019hellaswag}, WinoGrande~\citep{sakaguchi2021winogrande}, and PiQA~\citep{bisk2020piqa}. We evaluate them on four representative LLM architectures: Qwen3\footnote{https://huggingface.co/Qwen/Qwen3-8B}, a distilled Llama3.1-8B checkpoint (\texttt{GPT-5-Distill-llama3.1-8B-Instruct}, denoted Llama3.1-8B$^*$ in tables)\footnote{https://huggingface.co/Jackrong/GPT-5-Distill-llama3.1-8B-Instruct}, Phi-4-mini-reasoning\footnote{https://huggingface.co/microsoft/Phi-4-mini-reasoning}, and MiMo-7B-RL\footnote{https://huggingface.co/XiaomiMiMo/MiMo-7B-RL}.
Detailed implementation information is provided in Appendix~\ref{apx:implementation-details}.

\subsection{Main Results}

\begin{table*}[t]
\centering
            {

    \renewcommand{\arraystretch}{0.9}
\begin{tabular}{llc|ccccc|c|c}
\toprule
\textbf{Model} & \textbf{Method} & \textbf{\#W} & \textbf{Arc\_E} & \textbf{Arc\_C} & \textbf{HellaS} & \textbf{WinoG} & \textbf{PiQA} & \textbf{Avg}  & \textbf{Acc. Drop} \\
\midrule

\multirow{7}{*}{Qwen3-8B}
 & BF16  & 16 & 94.70 & 94.28 & 79.17 & 83.03 & 90.75 & 88.39  & - \\
\cmidrule(lr){2-10}
 & GPTQ  & 4 & 94.36 & 92.83 & 75.40 & 78.30 & 87.60 & 85.70  &2.69
\\
 & +FAQ  & 4 & 94.19 & 93.17 & 75.93 & 79.40 & 88.68 & 86.27  &2.11
\\
 & \cellcolor{gray!20}+QRPE & \cellcolor{gray!20}4 & \cellcolor{gray!20}\textbf{94.49} & \cellcolor{gray!20}\textbf{93.43} & \cellcolor{gray!20}\textbf{77.00} & \cellcolor{gray!20}\textbf{79.87} & \cellcolor{gray!20}\textbf{89.66} & \cellcolor{gray!20}\textbf{86.89}  & \cellcolor{gray!20}\textbf{1.50}
\\
\cmidrule(lr){2-10}
 & GPTQ  & 8 & 94.32 & 93.69 & 78.58 & 80.82 & 89.34 & 87.35  &1.04
\\
 & +FAQ  & 8 & 94.44 & 93.87 & 78.84 & 81.65 & 90.18 & 87.80  &0.59
\\
 & \cellcolor{gray!20}+QRPE & \cellcolor{gray!20}8 & \cellcolor{gray!20}\textbf{94.57} & \cellcolor{gray!20}\textbf{94.28} & \cellcolor{gray!20}\textbf{79.17} & \cellcolor{gray!20}\textbf{82.64} & \cellcolor{gray!20}\textbf{90.26} & \cellcolor{gray!20}\textbf{88.18}  & \cellcolor{gray!20}\textbf{0.20}\\

\midrule

\multirow{7}{*}{\shortstack[l]{Llama3.1-8B$^*$}}
 & BF16  & 16 & 88.97 & 80.63 & 73.27 & 61.80 & 83.08 & 77.55  & - \\
\cmidrule(lr){2-10}
 & GPTQ  & 4 & 85.11 & 75.15 & 56.22 & 57.50 & 76.28 & 70.05  &7.50
\\
 & +FAQ  & 4 & 87.08 & 77.99 & 71.95 & 58.01 & 80.47 & 75.10  &2.45
\\
 & \cellcolor{gray!20}+QRPE & \cellcolor{gray!20}4 & \cellcolor{gray!20}\textbf{88.13} & \cellcolor{gray!20}\textbf{78.50} & \cellcolor{gray!20}\textbf{72.26} & \cellcolor{gray!20}\textbf{60.30} & \cellcolor{gray!20}\textbf{82.26} & \cellcolor{gray!20}\textbf{76.29}  & \cellcolor{gray!20}\textbf{1.26}
\\
\cmidrule(lr){2-10}
 & GPTQ  & 8 & 85.90 & 76.54 & 57.90 & 58.58 & 78.44 & 71.47  & 6.08
\\
 & +FAQ  & 8 & 87.88 & 79.01 & 72.35 & 58.64 & 80.79 & 75.73  & 1.82
\\
 & \cellcolor{gray!20}+QRPE & \cellcolor{gray!20}8 & \cellcolor{gray!20}\textbf{88.60} & \cellcolor{gray!20}\textbf{79.96} & \cellcolor{gray!20}\textbf{72.80} & \cellcolor{gray!20}\textbf{61.06} & \cellcolor{gray!20}\textbf{82.05} & \cellcolor{gray!20}\textbf{76.89}  & \cellcolor{gray!20}\textbf{0.66}\\

\midrule

\multirow{7}{*}{Phi-4-mini}
 & BF16  & 16 & 81.69 & 80.89 & 59.85 & 69.30 & 71.71 & 72.69  & - \\
\cmidrule(lr){2-10}
 & GPTQ  & 4 & 74.92 & 68.26 & 40.65 & 54.22 & 61.26 & 59.86  &12.83
\\
 & +FAQ  & 4 & 69.40 & 63.99 & 49.16 & \textbf{68.82} & 63.22 & 62.92  &9.77
\\
 & \cellcolor{gray!20}+QRPE & \cellcolor{gray!20}4 & \cellcolor{gray!20}\textbf{79.29} & \cellcolor{gray!20}\textbf{73.55} & \cellcolor{gray!20}\textbf{53.74} & \cellcolor{gray!20}64.96 & \cellcolor{gray!20}\textbf{67.36} & \cellcolor{gray!20}\textbf{67.78}  & \cellcolor{gray!20}\textbf{4.91}
\\
\cmidrule(lr){2-10}
 & GPTQ  & 8 & 80.43 & 79.18 & 59.13 & 67.01 & 69.80 & 71.11  &1.58
\\
 & +FAQ  & 8 & 81.58 & \textbf{81.60} & \textbf{59.42} & 68.28 & \textbf{71.25} & 72.43  &0.26
\\
 & \cellcolor{gray!20}+QRPE & \cellcolor{gray!20}8 & \cellcolor{gray!20}\textbf{81.65} & \cellcolor{gray!20}81.08 & \cellcolor{gray!20}59.02 & \cellcolor{gray!20}\textbf{69.88} & \cellcolor{gray!20}70.93 & \cellcolor{gray!20}\textbf{72.51}  & \cellcolor{gray!20}\textbf{0.18}\\

\midrule

\multirow{7}{*}{MiMo-7B}
 & BF16  & 16 & 93.43 & 92.06 & 74.25 & 82.72 & 89.17 & 86.33  & - \\
\cmidrule(lr){2-10}
 & GPTQ  & 4 & 91.88 & 89.33 & 71.12 & 79.08 & 86.13 & 83.51  &2.82
\\
 & +FAQ  & 4 & \textbf{92.62} & 90.28 & \textbf{71.94} & \textbf{80.10} & \textbf{86.96} & \textbf{84.38}  & \textbf{1.95}
\\
 & \cellcolor{gray!20}+QRPE & \cellcolor{gray!20}4 & \cellcolor{gray!20}92.13 & \cellcolor{gray!20}\textbf{90.44} & \cellcolor{gray!20}71.36 & \cellcolor{gray!20}79.95 & \cellcolor{gray!20}86.89 & \cellcolor{gray!20}84.15  & \cellcolor{gray!20}2.17
\\
\cmidrule(lr){2-10}
 & GPTQ  & 8 & 92.68 & 90.02 & 72.97 & 79.48 & 87.60 & 84.55  &1.78
\\
 & +FAQ  & 8 & 92.87 & 91.03 & 73.60 & 81.25 & 88.18 & 85.38  &0.94
\\
 & \cellcolor{gray!20}+QRPE & \cellcolor{gray!20}8 & \cellcolor{gray!20}\textbf{93.27} & \cellcolor{gray!20}\textbf{92.06} & \cellcolor{gray!20}\textbf{73.82} & \cellcolor{gray!20}\textbf{82.16} & \cellcolor{gray!20}\textbf{88.52} & \cellcolor{gray!20}\textbf{85.97}  & \cellcolor{gray!20}\textbf{0.36}\\

\bottomrule
\end{tabular}%
}
\caption{Comparison of quantization methods across models and benchmarks. 
All quantized results are based on GPTQ. ``+FAQ'' indicates that the 
calibration data for GPTQ is produced via FAQ. ``+QRPE'' further applies 
QRPE preprocessing prior to FAQ-based calibration data generation 
(i.e., GPTQ+FAQ+QRPE). Llama3.1-8B$^*$ denotes the distilled checkpoint \texttt{Jackrong/GPT-5-Distill-llama3.1-8B-Instruct}.}
\label{tab:main_results}
\end{table*}

Table~\ref{tab:main_results} presents our comprehensive evaluation results across four diverse LLM architectures and five common sense reasoning benchmarks. We compare QRPE against the standard GPTQ baseline and the FAQ method under both INT4 and INT8 quantization settings.

\textbf{Overall Performance Gains.}
QRPE improves over both baselines in most experimental configurations, though individual per-benchmark comparisons are mixed. QRPE achieves 86.89 average accuracy for Qwen3-8B under INT4 quantization, a gain of 1.19 points over GPTQ (85.70) and 0.62 points over FAQ (86.27). Under INT8, its average accuracy is 0.18--0.66 points below BF16 across models, compared with 0.26--1.82 points for FAQ.
For Phi-4-mini-reasoning under INT8 quantization, QRPE reaches 72.51 average accuracy, compared with 72.69 for BF16.

\textbf{Win/Loss Pattern.} Across the 40 individual (model, bit-width, benchmark) cells of Table~\ref{tab:main_results}, QRPE is higher than FAQ in 32 and lower in 8. It is higher on all five benchmarks at both bit-widths for Qwen3-8B and Llama3.1-8B, mixed for Phi-4-mini-reasoning and MiMo-7B; MiMo-7B at INT4 is the one configuration where FAQ attains the higher average (84.38 vs.\ 84.15). The INT4 reduction in accuracy loss over GPTQ varies accordingly: 22.7\% (MiMo-7B), 44.35\% (Qwen3-8B), 61.7\% (Phi-4-mini-reasoning), 83.2\% (Llama3.1-8B).

\textbf{Model-Specific Analysis.} Within the evaluated settings, the gains are largest on quantization-sensitive models with substantial recoverable headroom. Llama3.1-8B degrades severely under vanilla GPTQ (70.05 at INT4, a 7.5 drop); FAQ recovers part of it (75.10) and QRPE reaches 76.29. Phi-4-mini is a case where FAQ harms some tasks at INT4 (Arc-E 74.92 to 69.40), whereas QRPE reaches an average of 67.78, a 7.92-point average gain over GPTQ. On Qwen3-8B and MiMo-7B, which degrade only mildly to begin with, the margins are correspondingly smaller. Qwen3-8B comparisons with FAQ over eight evaluation-batch means are summarized in Appendix~\ref{apx:statistical-reporting}.

\subsection{Hyperparameter Selection}
\label{hyperparam-selection}

To identify the configuration used in our main experiments, we conduct a hyperparameter exploration across three critical dimensions.
$O$: The number of generator slots used in the rollout phase ($K$ in Section~\ref{method}); slots may use the same model.
$N$: The number of evolution iterations, each processing one seed query.
$I$: The bit-width used to compute the quantization loss (Reward) during the evolution loop.
The analysis is performed on Qwen3-8B using challenging mathematical and coding benchmarks (AIME2024/2025~\citep{aime}, MATH-500~\citep{lightman2023math500}, and LiveCodeBench\_v5~\citep{jain2024livecodebench}). The results for target 4-bit and 8-bit quantization are summarized in Table~\ref{tab:scaling-int4} and Table~\ref{tab:scaing-int8}, respectively.

\textbf{Impact of Sample Count ($N$).} Performance is not monotonic in $N$. For INT4 targets, across the five $(O, I)$ settings for which we sweep $N$, the average score rises monotonically in one setting, falls monotonically in one, and fluctuates in the remaining three. The fluctuation is concentrated in the AIME subsets, which contain only 30 problems each, whereas MATH-500 varies by at most 0.51 points across $N$ within each swept $(O,I)$ setting (Table~\ref{apx-tab:scaling-int4}). We therefore treat $N$ not as an independent axis with its own trend but as one term in an $(O, N, I)$ interaction: the effect of increasing $N$ depends on the ensemble size and the reward bit-width it is paired with, and differences of the order of one point may fall within run-to-run variation rather than reflect a robust trend. We adopt $N=256$ because it attains the best score in the best-performing $(O, I)$ configuration, using 256 evolution iterations.

\textbf{Impact of Ensemble Diversity ($O$).} We examine how the composition of the generator ensemble $\mathcal{G}$ affects calibration performance. We compared ensembles of size $O=3$ (8B, 32B, 30B-A3B), $O=4$ (adding 14B), and $O=5$ (adding 4B). Among the evaluated configurations, $O=4, N=256, I=8$ achieves the highest average at both target bit-widths: 71.53 for INT4 and 73.08 for INT8.

\textbf{Impact of Bit-width ($I$).} The parameter $I$ represents the precision of the reward signal used to guide prompt evolution. We explored using both INT4 ($I=4$) and INT8 ($I=8$) quantization losses as the guiding metric. Using $I=8$ yields higher average scores than $I=4$ in five of seven matched $(O,N)$ settings for INT4 targets and four of seven for INT8 targets. We select $I=8$ as part of the best-performing $O=4,N=256$ configuration.

Based on this hyperparameter analysis (conducted only on Qwen3-8B), we identify the $O=4, N=256, I=8$ configuration (highlighted in blue in Table~\ref{tab:scaling-int4} and \ref{tab:scaing-int8}) as the best-performing setup. All main GPTQ experiments across target models and final bit-widths reuse this evolution configuration without per-model or per-bit-width retuning; each target model's evolved Experience Library is reused for both INT4 and INT8 final quantization. The AWQ instantiation uses $O=4, N=256, I=4$ without a separate hyperparameter search (Appendix~\ref{apx:cost}). The candidate-generation and trial-quantization counts scale as $O\times N$; the GPTQ $I=8$ loop was not instrumented.

\begin{table*}[t]
\centering
\resizebox{\textwidth}{!}{%
\begin{tabular}{llc|ccccc|c}
\toprule
\textbf{Model} & \textbf{Generator} & \textbf{\#W} & \textbf{Arc\_E} & \textbf{Arc\_C} & \textbf{HellaS} & \textbf{WinoG} & \textbf{PiQA} & \textbf{Avg}  \\
\midrule

\multirow{2}{*}{\shortstack[l]{Llama3.1-8B$^*$}}

 & Qwen3-8B  & 4 & 84.18& 74.32& 56.14& 55.56& 77.15& 69.47\\
 & Qwen3-8B  & 8 & 86.07& 77.30& 58.47& 58.72& 78.62& 71.84\\

\bottomrule
\end{tabular}%
}
\caption{Results with Qwen3-8B generator in the QRPE process for Llama3.1-8B$^*$ .}
\label{tab:ablation2}
\end{table*}

\subsection{Generator Composition Analysis}

To evaluate the influence of generator reasoning capability on quantization robustness, we extend our analysis to the entire Qwen3 model family (0.6B, 1.7B, 4B, 8B, 14B, 32B, and 30B-A3B variants~\citep{qwen3technicalreport}), and compare three ensemble configurations on Qwen3-8B: Stronger-Homologous ($O_{strong}$), Weaker-Homologous ($O_{weak}$), and Self-Homologous ($O_{self}$). At $N=256$, Table~\ref{tab:ablation} shows that the $O_{strong}$ configuration (utilizing models up to 32B) achieves the highest average at both target bit-widths. The $O_{self}$ configuration (using the 8B target model itself) ranks second by average accuracy, outperforming the $O_{weak}$ ensemble. This supports using the target model for rollout when stronger homologous generators are unavailable; the configuration still uses an external Refiner. A comprehensive analysis of these results and their implications is provided in Appendix~\ref{apx:generator-composition-analysis}.

\subsection{Generalization Across Quantizers}
\label{quantizer-generalization}

\begin{table*}[t]
\centering
\resizebox{\textwidth}{!}{%
\begin{tabular}{ll|ccccc|c}
\toprule
\textbf{Quantizer} & \textbf{Calibration} & \textbf{Arc\_E} & \textbf{Arc\_C} & \textbf{HellaS} & \textbf{WinoG} & \textbf{PiQA} & \textbf{Avg} \\
\midrule
\multicolumn{2}{c|}{BF16} & 94.70 & 94.28 & 79.17 & 83.03 & 90.75 & 88.39 \\
\midrule
\multirow{3}{*}{GPTQ INT4}
 & default (NuminaMath-1.5)   & 94.36 & 92.83 & 75.40 & 78.30 & 87.60 & 85.70 \\
 & \quad + random reward      & 94.23 & 93.00 & 77.06 & 79.64 & 89.39 & 86.66 \\
 & \quad + QRPE               & 94.49 & 93.43 & 77.00 & 79.87 & 89.66 & \textbf{86.89} \\
\midrule
\multirow{3}{*}{GPTQ INT8}
 & default (NuminaMath-1.5)   & 94.32 & 93.69 & 78.58 & 80.82 & 89.34 & 87.35 \\
 & \quad + random reward      & 94.23 & 93.60 & 78.28 & 81.14 & 89.23 & 87.30 \\
 & \quad + QRPE               & 94.57 & 94.28 & 79.17 & 82.64 & 90.26 & \textbf{88.18} \\
\midrule
\multirow{4}{*}{AWQ INT4}
 & default (NuminaMath-1.5)   & 94.43 & 93.12 & 76.86 & 79.43 & 88.91 & 86.55 \\
 & \quad + FAQ                & 94.41 & 93.21 & 76.93 & 79.17 & 88.86 & 86.52 \\
 & \quad + random reward      & 94.37 & 93.21 & 76.97 & 79.61 & 87.93 & 86.42 \\
 & \quad + QRPE               & 94.49 & 93.60 & 77.20 & 79.87 & 89.72 & \textbf{86.98} \\
\bottomrule
\end{tabular}%
}
\caption{Quantizer generalization and reward ablation on Qwen3-8B. QRPE is instantiated on GPTQ (INT4/INT8) and on AWQ (INT4); for AWQ the reward is AWQ's own reconstruction loss, and the AWQ ``+ FAQ'' baseline uses identical seed queries, quantization settings, and evaluation protocols. In the \emph{random reward} ablation, every candidate receives an i.i.d.\ score drawn from $\mathcal{U}(0,100)$ while all other components are unchanged. \textbf{Bold} marks the best average within each quantizer setting.}
\label{tab:quantizer-ablation}
\end{table*}

\textbf{Instantiating QRPE on AWQ.} Our formulation only requires the target quantizer to expose a reconstruction-error signal that can be evaluated for an individual candidate. To test whether QRPE transfers beyond GPTQ, we instantiate it on AWQ, replacing GPTQ's Hessian-weighted objective with AWQ's own layer-wise reconstruction loss as the reward and leaving the remainder of the pipeline unchanged. On Qwen3-8B at INT4, QRPE raises the AWQ average from 86.55 (default) and 86.52 (FAQ) to 86.98 (Table~\ref{tab:quantizer-ablation}), achieving absolute gains of +0.43 over default calibration and +0.46 over FAQ while improving over FAQ on all five benchmarks. The margin is smaller than under GPTQ, and AWQ validation currently covers one model and precision setting.

\textbf{Contribution of Quantization Feedback.} A natural concern is whether the improvement stems from the reward itself or merely from regenerating calibration answers with an LLM ensemble. We therefore ablate the reward: every candidate receives an i.i.d.\ score drawn from $\mathcal{U}(0,100)$, while the generator ensemble, Refiner, library initialization and update procedure, iteration count, and final data-generation protocol are kept fixed. No trial quantization is performed in this control, and its generated calibration set is reused across all three quantizer settings. Removing the loss signal degrades the result under AWQ INT4 (86.42, below the 86.55 default) and under GPTQ INT8 (87.30, below the 87.35 default), and at GPTQ INT4 it reaches 86.66, below the 86.89 obtained with the true reward. QRPE outperforms the random-reward variant in all three settings, indicating that the quantization loss contributes beyond the effect of regenerating calibration answers alone. The control omits trial quantization and therefore does not match compute cost. Appendix~\ref{apx:reverse-reward} reports an additional reverse-reward control.

\textbf{Component Ablations and Direct Candidate Selection.} To isolate the added value of iterative prompt evolution and Experience Library maintenance beyond loss-based candidate filtering, we evaluate three additional Qwen3-8B GPTQ controls under matched seed queries, generator ensemble ($O=4$), iterations ($N=256$), reward bit-width ($I=8$), and final calibration budget: \emph{no-lib} (retaining semantic extraction but overwriting the prompt with only the latest $A_{\text{text}}$ without history accumulation), \emph{no-ref} (skipping both Refiner calls and passing the lowest-loss candidate's full answer directly to the next prompt), and \emph{Direct selection} (using a fixed empty-experience template and directly collecting the 256 lowest-loss query-answer pairs as final calibration data without Refiner calls or FAQ regeneration). Full per-benchmark results are reported in Appendix~\ref{apx:component-ablations} (Table~\ref{tab:component-ablations}). On five-benchmark average accuracy (INT4/INT8), QRPE (86.89/88.18) outperforms Direct selection (86.50/87.69; +0.39/+0.49), no-lib (86.44/87.50; +0.45/+0.68), and no-ref (86.32/87.48; +0.57/+0.70), supporting the contribution of accumulated Experience Library maintenance beyond direct low-loss filtering in this setting.

\subsection{Homologous vs Heterologous Generator}

To investigate the cross-architecture transferability of QRPE, we evaluate the performance of Llama3.1-8B using a heterologous generator (Qwen3-8B). As shown in Table~\ref{tab:ablation2}, this cross-family configuration leads to significant performance degradation compared to the homologous (self-guided) results in Table~\ref{tab:main_results}: average accuracy drops from 76.29 to 69.47 for INT4, and from 76.89 to 71.84 for INT8. One possible explanation is that calibration data
generated by Qwen3-8B is less well matched to the
target model's calibration needs than data generated
by the target model itself. These results highlight
the importance of generator choice and favor the
homologous generator in this evaluated setting.

\section{Conclusions}

We presented QRPE, a training-free framework that uses a quantizer's own reconstruction loss as a reward to evolve the prompts that generate calibration data. Across four model families it attains the best average accuracy in most settings we evaluate, with INT8 averages within 0.18--0.66 points of BF16. The Experience Library can be reused across the studied bit-widths without inference-time overhead; evolution-loop cost is reported in Appendix~\ref{apx:cost}.

\section*{Limitations}

The effectiveness of QRPE can be influenced by specific choices in the iterative evolution process, such as the Refiner LLM, the candidate count per iteration, and the composition of the homologous generator ensemble. Performance varies across model families and bit-widths, particularly under INT4 quantization. The best-performing generator composition can also vary with the compute budget---for instance, under restricted sample counts a weaker homologous ensemble may occasionally match or exceed a stronger one---suggesting a valuable avenue for future research into adaptive, budget-aware calibration scheduling.

Finally, QRPE is an empirical method: we do not provide a validated mechanistic account of why the evolved calibration data yields lower quantization error, and we leave such a characterization to future work. We do not establish monotonic improvement across iterations. All calibration seeds in this study are drawn from NuminaMath-1.5, and AWQ validation currently covers a single model and precision setting; evaluating additional calibration sources, models, and quantizers remains future work. The reported statistical intervals quantify evaluation-batch variability, not variability across independent evolution runs.

\bibliography{custom}

@inproceedings{dettmers2022gpt3int88bitmatrixmultiplication,
  author       = {Tim Dettmers and
                  Mike Lewis and
                  Younes Belkada and
                  Luke Zettlemoyer},
  editor       = {Sanmi Koyejo and
                  S. Mohamed and
                  A. Agarwal and
                  Danielle Belgrave and
                  K. Cho and
                  A. Oh},
  title        = {GPT3.int8(): 8-bit Matrix Multiplication for Transformers at Scale},
  booktitle    = {Advances in Neural Information Processing Systems 35: Annual Conference
                  on Neural Information Processing Systems 2022, NeurIPS 2022, New Orleans,
                  LA, USA, November 28 - December 9, 2022},
  year         = {2022},
  url          = {http://papers.nips.cc/paper\_files/paper/2022/hash/c3ba4962c05c49636d4c6206a97e9c8a-Abstract-Conference.html},
  bibsource    = {dblp computer science bibliography, https://dblp.org}
}

@inproceedings{frantar2023gptq,
  author       = {Elias Frantar and
                  Saleh Ashkboos and
                  Torsten Hoefler and
                  Dan Alistarh},
  title        = {{OPTQ:} Accurate Quantization for Generative Pre-trained Transformers},
  booktitle    = {The Eleventh International Conference on Learning Representations,
                  {ICLR} 2023, Kigali, Rwanda, May 1-5, 2023},
  publisher    = {OpenReview.net},
  year         = {2023},
  url          = {https://openreview.net/forum?id=tcbBPnfwxS},
  bibsource    = {dblp computer science bibliography, https://dblp.org}
}

@inproceedings{ashkboos2024quarot,
  author       = {Saleh Ashkboos and
                  Amirkeivan Mohtashami and
                  Maximilian L. Croci and
                  Bo Li and
                  Pashmina Cameron and
                  Martin Jaggi and
                  Dan Alistarh and
                  Torsten Hoefler and
                  James Hensman},
  editor       = {Amir Globersons and
                  Lester Mackey and
                  Danielle Belgrave and
                  Angela Fan and
                  Ulrich Paquet and
                  Jakub M. Tomczak and
                  Cheng Zhang},
  title        = {QuaRot: Outlier-Free 4-Bit Inference in Rotated LLMs},
  booktitle    = {Advances in Neural Information Processing Systems 38: Annual Conference
                  on Neural Information Processing Systems 2024, NeurIPS 2024, Vancouver,
                  BC, Canada, December 10 - 15, 2024},
  year         = {2024},
  url          = {http://papers.nips.cc/paper\_files/paper/2024/hash/b5b939436789f76f08b9d0da5e81af7c-Abstract-Conference.html},
  bibsource    = {dblp computer science bibliography, https://dblp.org}
}

@inproceedings{liu2024spinquant,
  author       = {Zechun Liu and
                  Changsheng Zhao and
                  Igor Fedorov and
                  Bilge Soran and
                  Dhruv Choudhary and
                  Raghuraman Krishnamoorthi and
                  Vikas Chandra and
                  Yuandong Tian and
                  Tijmen Blankevoort},
  title        = {SpinQuant: {LLM} Quantization with Learned Rotations},
  booktitle    = {The Thirteenth International Conference on Learning Representations,
                  {ICLR} 2025, Singapore, April 24-28, 2025},
  publisher    = {OpenReview.net},
  year         = {2025},
  url          = {https://openreview.net/forum?id=ogO6DGE6FZ},
  bibsource    = {dblp computer science bibliography, https://dblp.org}
}

@article{xiao2025faq,
  author       = {Haiyang Xiao and
                  Weiqing Li and
                  Jinyue Guo and
                  Guochao Jiang and
                  Guohua Liu and
                  Yuewei Zhang},
  title        = {{FAQ:} Mitigating Quantization Error via Regenerating Calibration
                  Data with Family-Aware Quantization},
  journal      = {CoRR},
  volume       = {abs/2601.11200},
  year         = {2026},
  url          = {https://doi.org/10.48550/arXiv.2601.11200},
  doi          = {10.48550/ARXIV.2601.11200},
  eprinttype   = {arXiv},
  eprint       = {2601.11200},
  bibsource    = {dblp computer science bibliography, https://dblp.org}
}

@article{krishnamoorthi2018quantizingdeepconvolutional,
  author       = {Raghuraman Krishnamoorthi},
  title        = {Quantizing deep convolutional networks for efficient inference: {A}
                  whitepaper},
  journal      = {CoRR},
  volume       = {abs/1806.08342},
  year         = {2018},
  url          = {http://arxiv.org/abs/1806.08342},
  eprinttype   = {arXiv},
  eprint       = {1806.08342},
  bibsource    = {dblp computer science bibliography, https://dblp.org}
}

@article{nagel2021awhitepaperonneural,
  author       = {Markus Nagel and
                  Marios Fournarakis and
                  Rana Ali Amjad and
                  Yelysei Bondarenko and
                  Mart van Baalen and
                  Tijmen Blankevoort},
  title        = {A White Paper on Neural Network Quantization},
  journal      = {CoRR},
  volume       = {abs/2106.08295},
  year         = {2021},
  url          = {https://arxiv.org/abs/2106.08295},
  eprinttype   = {arXiv},
  eprint       = {2106.08295},
  bibsource    = {dblp computer science bibliography, https://dblp.org}
}

@inproceedings{zheng2025foem,
  author       = {Xingyu Zheng and
                  Haotong Qin and
                  Yuye Li and
                  Haoran Chu and
                  Jiakai Wang and
                  Jinyang Guo and
                  Michele Magno and
                  Xianglong Liu},
  editor       = {Sven Koenig and
                  Chad Jenkins and
                  Matthew E. Taylor},
  title        = {First-Order Error Matters: Accurate Compensation for Quantized Large
                  Language Models},
  booktitle    = {Fortieth {AAAI} Conference on Artificial Intelligence, Thirty-Eighth
                  Conference on Innovative Applications of Artificial Intelligence,
                  Sixteenth Symposium on Educational Advances in Artificial Intelligence,
                  {AAAI} 2026, Singapore, January 20-27, 2026},
  pages        = {28883--28891},
  publisher    = {{AAAI} Press},
  year         = {2026},
  url          = {https://doi.org/10.1609/aaai.v40i34.40123},
  doi          = {10.1609/AAAI.V40I34.40123},
  bibsource    = {dblp computer science bibliography, https://dblp.org}
}

@article{irina2025fair-gptq,
  author       = {Irina Proskurina and
                  Guillaume Metzler and
                  Julien Velcin},
  title        = {Fair-GPTQ: Bias-Aware Quantization for Large Language Models},
  journal      = {CoRR},
  volume       = {abs/2509.15206},
  year         = {2025},
  url          = {https://doi.org/10.48550/arXiv.2509.15206},
  doi          = {10.48550/ARXIV.2509.15206},
  eprinttype   = {arXiv},
  eprint       = {2509.15206},
  bibsource    = {dblp computer science bibliography, https://dblp.org}
}

@inproceedings{hu2025ostquant,
  author       = {Xing Hu and
                  Yuan Cheng and
                  Dawei Yang and
                  Zhixuan Chen and
                  Zukang Xu and
                  Jiangyong Yu and
                  Chen Xu and
                  Zhihang Yuan and
                  Zhe Jiang and
                  Sifan Zhou},
  title        = {OSTQuant: Refining Large Language Model Quantization with Orthogonal
                  and Scaling Transformations for Better Distribution Fitting},
  booktitle    = {The Thirteenth International Conference on Learning Representations,
                  {ICLR} 2025, Singapore, April 24-28, 2025},
  publisher    = {OpenReview.net},
  year         = {2025},
  url          = {https://openreview.net/forum?id=rAcgDBdKnP},
  bibsource    = {dblp computer science bibliography, https://dblp.org}
}

@article{breugel2025fptquant,
  author       = {Boris van Breugel and
                  Yelysei Bondarenko and
                  Paul N. Whatmough and
                  Markus Nagel},
  title        = {FPTQuant: Function-Preserving Transforms for {LLM} Quantization},
  journal      = {CoRR},
  volume       = {abs/2506.04985},
  year         = {2025},
  url          = {https://doi.org/10.48550/arXiv.2506.04985},
  doi          = {10.48550/ARXIV.2506.04985},
  eprinttype   = {arXiv},
  eprint       = {2506.04985},
  bibsource    = {dblp computer science bibliography, https://dblp.org}
}

@inproceedings{li2021brecq,
  author       = {Yuhang Li and
                  Ruihao Gong and
                  Xu Tan and
                  Yang Yang and
                  Peng Hu and
                  Qi Zhang and
                  Fengwei Yu and
                  Wei Wang and
                  Shi Gu},
  title        = {{BRECQ:} Pushing the Limit of Post-Training Quantization by Block
                  Reconstruction},
  booktitle    = {9th International Conference on Learning Representations, {ICLR} 2021,
                  Virtual Event, Austria, May 3-7, 2021},
  publisher    = {OpenReview.net},
  year         = {2021},
  url          = {https://openreview.net/forum?id=POWv6hDd9XH},
  bibsource    = {dblp computer science bibliography, https://dblp.org}
}

@inproceedings{dettmers2024spqr,
  author       = {Tim Dettmers and
                  Ruslan Svirschevski and
                  Vage Egiazarian and
                  Denis Kuznedelev and
                  Elias Frantar and
                  Saleh Ashkboos and
                  Alexander Borzunov and
                  Torsten Hoefler and
                  Dan Alistarh},
  title        = {SpQR: {A} Sparse-Quantized Representation for Near-Lossless {LLM}
                  Weight Compression},
  booktitle    = {The Twelfth International Conference on Learning Representations,
                  {ICLR} 2024, Vienna, Austria, May 7-11, 2024},
  publisher    = {OpenReview.net},
  year         = {2024},
  url          = {https://openreview.net/forum?id=Q1u25ahSuy},
  bibsource    = {dblp computer science bibliography, https://dblp.org}
}

@inproceedings{ou2024amlq,
  title={Adaptive quantization error reconstruction for llms with mixed precision},
  author={Ou, Lin and Xia, Jinpeng and Zhang, Yuewei and Hao, Chuzhan and Wang, Hao Henry},
  booktitle={First Conference on Language Modeling},
  year={2024}
}

@inproceedings{kim2024squeezellm,
  author       = {Sehoon Kim and
                  Coleman Hooper and
                  Amir Gholami and
                  Zhen Dong and
                  Xiuyu Li and
                  Sheng Shen and
                  Michael W. Mahoney and
                  Kurt Keutzer},
  title        = {SqueezeLLM: Dense-and-Sparse Quantization},
  booktitle    = {Forty-first International Conference on Machine Learning, {ICML} 2024,
                  Vienna, Austria, July 21-27, 2024},
  publisher    = {OpenReview.net},
  year         = {2024},
  url          = {https://openreview.net/forum?id=0jpbpFia8m},
  bibsource    = {dblp computer science bibliography, https://dblp.org}
}

@inproceedings{huang2025slimllm,
  author       = {Wei Huang and
                  Haotong Qin and
                  Yangdong Liu and
                  Yawei Li and
                  Qinshuo Liu and
                  Xianglong Liu and
                  Luca Benini and
                  Michele Magno and
                  Shiming Zhang and
                  Xiaojuan Qi},
  title        = {SliM-LLM: Salience-Driven Mixed-Precision Quantization for Large Language
                  Models},
  booktitle    = {Forty-second International Conference on Machine Learning, {ICML}
                  2025, Vancouver, BC, Canada, July 13-19, 2025},
  publisher    = {OpenReview.net},
  year         = {2025},
  url          = {https://openreview.net/forum?id=PO9bBEPNWy},
  bibsource    = {dblp computer science bibliography, https://dblp.org}
}

@inproceedings{lee2023flexround,
  author       = {Jung Hyun Lee and
                  Jeonghoon Kim and
                  Se Jung Kwon and
                  Dongsoo Lee},
  editor       = {Andreas Krause and
                  Emma Brunskill and
                  Kyunghyun Cho and
                  Barbara Engelhardt and
                  Sivan Sabato and
                  Jonathan Scarlett},
  title        = {FlexRound: Learnable Rounding based on Element-wise Division for Post-Training
                  Quantization},
  booktitle    = {International Conference on Machine Learning, {ICML} 2023, 23-29 July
                  2023, Honolulu, Hawaii, {USA}},
  series       = {Proceedings of Machine Learning Research},
  volume       = {202},
  pages        = {18913--18939},
  publisher    = {{PMLR}},
  year         = {2023},
  url          = {https://proceedings.mlr.press/v202/lee23h.html},
  bibsource    = {dblp computer science bibliography, https://dblp.org}
}

@inproceedings{cai2020zeroq,
  author       = {Yaohui Cai and
                  Zhewei Yao and
                  Zhen Dong and
                  Amir Gholami and
                  Michael W. Mahoney and
                  Kurt Keutzer},
  title        = {ZeroQ: {A} Novel Zero Shot Quantization Framework},
  booktitle    = {2020 {IEEE/CVF} Conference on Computer Vision and Pattern Recognition,
                  {CVPR} 2020, Seattle, WA, USA, June 13-19, 2020},
  pages        = {13166--13175},
  publisher    = {Computer Vision Foundation / {IEEE}},
  year         = {2020},
  url          = {https://openaccess.thecvf.com/content\_CVPR\_2020/html/Cai\_ZeroQ\_A\_Novel\_Zero\_Shot\_Quantization\_Framework\_CVPR\_2020\_paper.html},
  doi          = {10.1109/CVPR42600.2020.01318},
  bibsource    = {dblp computer science bibliography, https://dblp.org}
}

@article{lin2024awq,
  author       = {Ji Lin and
                  Jiaming Tang and
                  Haotian Tang and
                  Shang Yang and
                  Guangxuan Xiao and
                  Song Han},
  title        = {{AWQ:} Activation-aware Weight Quantization for On-Device {LLM} Compression
                  and Acceleration},
  journal      = {GetMobile Mob. Comput. Commun.},
  volume       = {28},
  number       = {4},
  pages        = {12--17},
  year         = {2024},
  url          = {https://doi.org/10.1145/3714983.3714987},
  doi          = {10.1145/3714983.3714987},
  bibsource    = {dblp computer science bibliography, https://dblp.org}
}

@inproceedings{transformers,
  author       = {Ashish Vaswani and
                  Noam Shazeer and
                  Niki Parmar and
                  Jakob Uszkoreit and
                  Llion Jones and
                  Aidan N. Gomez and
                  Lukasz Kaiser and
                  Illia Polosukhin},
  editor       = {Isabelle Guyon and
                  Ulrike von Luxburg and
                  Samy Bengio and
                  Hanna M. Wallach and
                  Rob Fergus and
                  S. V. N. Vishwanathan and
                  Roman Garnett},
  title        = {Attention is All you Need},
  booktitle    = {Advances in Neural Information Processing Systems 30: Annual Conference
                  on Neural Information Processing Systems 2017, December 4-9, 2017,
                  Long Beach, CA, {USA}},
  pages        = {5998--6008},
  year         = {2017},
  url          = {https://proceedings.neurips.cc/paper/2017/hash/3f5ee243547dee91fbd053c1c4a845aa-Abstract.html},
  bibsource    = {dblp computer science bibliography, https://dblp.org}
}

@article{qwen3technicalreport,
  title={Qwen3 technical report},
  author={Yang, An and Li, Anfeng and Yang, Baosong and Zhang, Beichen and Hui, Binyuan and Zheng, Bo and Yu, Bowen and Gao, Chang and Huang, Chengen and Lv, Chenxu and others},
  journal={arXiv preprint arXiv:2505.09388},
  year={2025}
}

@misc{evalscope_2024,
    title={{EvalScope}: Evaluation Framework for Large Models},
    author={ModelScope Team},
    year={2024},
    url={https://github.com/modelscope/evalscope}
}

@inproceedings{zheng2024sglang,
  author       = {Lianmin Zheng and
                  Liangsheng Yin and
                  Zhiqiang Xie and
                  Chuyue Sun and
                  Jeff Huang and
                  Cody Hao Yu and
                  Shiyi Cao and
                  Christos Kozyrakis and
                  Ion Stoica and
                  Joseph E. Gonzalez and
                  Clark W. Barrett and
                  Ying Sheng},
  editor       = {Amir Globersons and
                  Lester Mackey and
                  Danielle Belgrave and
                  Angela Fan and
                  Ulrich Paquet and
                  Jakub M. Tomczak and
                  Cheng Zhang},
  title        = {SGLang: Efficient Execution of Structured Language Model Programs},
  booktitle    = {Advances in Neural Information Processing Systems 38: Annual Conference
                  on Neural Information Processing Systems 2024, NeurIPS 2024, Vancouver,
                  BC, Canada, December 10 - 15, 2024},
  year         = {2024},
  url          = {http://papers.nips.cc/paper\_files/paper/2024/hash/724be4472168f31ba1c9ac630f15dec8-Abstract-Conference.html},
  bibsource    = {dblp computer science bibliography, https://dblp.org}
}

@inproceedings{merity2016pointerwiki,
  author       = {Stephen Merity and
                  Caiming Xiong and
                  James Bradbury and
                  Richard Socher},
  title        = {Pointer Sentinel Mixture Models},
  booktitle    = {5th International Conference on Learning Representations, {ICLR} 2017,
                  Toulon, France, April 24-26, 2017, Conference Track Proceedings},
  publisher    = {OpenReview.net},
  year         = {2017},
  url          = {https://openreview.net/forum?id=Byj72udxe},
  bibsource    = {dblp computer science bibliography, https://dblp.org}
}

@article{raffel2020exploringc4,
  author       = {Colin Raffel and
                  Noam Shazeer and
                  Adam Roberts and
                  Katherine Lee and
                  Sharan Narang and
                  Michael Matena and
                  Yanqi Zhou and
                  Wei Li and
                  Peter J. Liu},
  title        = {Exploring the Limits of Transfer Learning with a Unified Text-to-Text
                  Transformer},
  journal      = {J. Mach. Learn. Res.},
  volume       = {21},
  pages        = {140:1--140:67},
  year         = {2020},
  url          = {https://jmlr.org/papers/v21/20-074.html},
  bibsource    = {dblp computer science bibliography, https://dblp.org}
}

@article{clark2018arc,
  title={Think you have solved question answering? try arc, the ai2 reasoning challenge},
  author={Clark, Peter and Cowhey, Isaac and Etzioni, Oren and Khot, Tushar and Sabharwal, Ashish and Schoenick, Carissa and Tafjord, Oyvind},
  journal={arXiv preprint arXiv:1803.05457},
  year={2018}
}

@inproceedings{zellers2019hellaswag,
  author       = {Rowan Zellers and
                  Ari Holtzman and
                  Yonatan Bisk and
                  Ali Farhadi and
                  Yejin Choi},
  editor       = {Anna Korhonen and
                  David R. Traum and
                  Llu{\'{\i}}s M{\`{a}}rquez},
  title        = {HellaSwag: Can a Machine Really Finish Your Sentence?},
  booktitle    = {Proceedings of the 57th Conference of the Association for Computational
                  Linguistics, {ACL} 2019, Florence, Italy, July 28- August 2, 2019,
                  Volume 1: Long Papers},
  pages        = {4791--4800},
  publisher    = {Association for Computational Linguistics},
  year         = {2019},
  url          = {https://doi.org/10.18653/v1/p19-1472},
  doi          = {10.18653/V1/P19-1472},
  bibsource    = {dblp computer science bibliography, https://dblp.org}
}

@inproceedings{bisk2020piqa,
  author       = {Yonatan Bisk and
                  Rowan Zellers and
                  Ronan Le Bras and
                  Jianfeng Gao and
                  Yejin Choi},
  title        = {{PIQA:} Reasoning about Physical Commonsense in Natural Language},
  booktitle    = {The Thirty-Fourth {AAAI} Conference on Artificial Intelligence, {AAAI}
                  2020, The Thirty-Second Innovative Applications of Artificial Intelligence
                  Conference, {IAAI} 2020, The Tenth {AAAI} Symposium on Educational
                  Advances in Artificial Intelligence, {EAAI} 2020, New York, NY, USA,
                  February 7-12, 2020},
  pages        = {7432--7439},
  publisher    = {{AAAI} Press},
  year         = {2020},
  url          = {https://doi.org/10.1609/aaai.v34i05.6239},
  doi          = {10.1609/AAAI.V34I05.6239},
  bibsource    = {dblp computer science bibliography, https://dblp.org}
}

@article{sakaguchi2021winogrande,
  author       = {Keisuke Sakaguchi and
                  Ronan Le Bras and
                  Chandra Bhagavatula and
                  Yejin Choi},
  title        = {WinoGrande: an adversarial winograd schema challenge at scale},
  journal      = {Commun. {ACM}},
  volume       = {64},
  number       = {9},
  pages        = {99--106},
  year         = {2021},
  url          = {https://doi.org/10.1145/3474381},
  doi          = {10.1145/3474381},
  bibsource    = {dblp computer science bibliography, https://dblp.org}
}

@misc{aime,
    title={AIME problems and solutions},
    author={AIME},
    year={2025},
    howpublished="\url{https://artofproblemsolving.com/wiki/index.php/AIME_Problems_and_Solutions}",
    
}

@inproceedings{lightman2023math500,
  author       = {Hunter Lightman and
                  Vineet Kosaraju and
                  Yuri Burda and
                  Harrison Edwards and
                  Bowen Baker and
                  Teddy Lee and
                  Jan Leike and
                  John Schulman and
                  Ilya Sutskever and
                  Karl Cobbe},
  title        = {Let's Verify Step by Step},
  booktitle    = {The Twelfth International Conference on Learning Representations,
                  {ICLR} 2024, Vienna, Austria, May 7-11, 2024},
  publisher    = {OpenReview.net},
  year         = {2024},
  url          = {https://openreview.net/forum?id=v8L0pN6EOi},
  bibsource    = {dblp computer science bibliography, https://dblp.org}
}

@inproceedings{jain2024livecodebench,
  author       = {Naman Jain and
                  King Han and
                  Alex Gu and
                  Wen{-}Ding Li and
                  Fanjia Yan and
                  Tianjun Zhang and
                  Sida Wang and
                  Armando Solar{-}Lezama and
                  Koushik Sen and
                  Ion Stoica},
  title        = {LiveCodeBench: Holistic and Contamination Free Evaluation of Large
                  Language Models for Code},
  booktitle    = {The Thirteenth International Conference on Learning Representations,
                  {ICLR} 2025, Singapore, April 24-28, 2025},
  publisher    = {OpenReview.net},
  year         = {2025},
  url          = {https://openreview.net/forum?id=chfJJYC3iL},
  bibsource    = {dblp computer science bibliography, https://dblp.org}
}

@inproceedings{xiao2024smoothquantaccurateefficientposttraining,
  author       = {Guangxuan Xiao and
                  Ji Lin and
                  Micka{\"{e}}l Seznec and
                  Hao Wu and
                  Julien Demouth and
                  Song Han},
  editor       = {Andreas Krause and
                  Emma Brunskill and
                  Kyunghyun Cho and
                  Barbara Engelhardt and
                  Sivan Sabato and
                  Jonathan Scarlett},
  title        = {SmoothQuant: Accurate and Efficient Post-Training Quantization for
                  Large Language Models},
  booktitle    = {International Conference on Machine Learning, {ICML} 2023, 23-29 July
                  2023, Honolulu, Hawaii, {USA}},
  series       = {Proceedings of Machine Learning Research},
  volume       = {202},
  pages        = {38087--38099},
  publisher    = {{PMLR}},
  year         = {2023},
  url          = {https://proceedings.mlr.press/v202/xiao23c.html},
  bibsource    = {dblp computer science bibliography, https://dblp.org}
}

@article{cai2025trainingfreegrpo,
  author       = {Yuzheng Cai and
                  Siqi Cai and
                  Yuchen Shi and
                  Zihan Xu and
                  Lichao Chen and
                  Yulei Qin and
                  Xiaoyu Tan and
                  Gang Li and
                  Zongyi Li and
                  Haojia Lin and
                  Yong Mao and
                  Ke Li and
                  Xing Sun},
  title        = {Training-Free Group Relative Policy Optimization},
  journal      = {CoRR},
  volume       = {abs/2510.08191},
  year         = {2025},
  url          = {https://doi.org/10.48550/arXiv.2510.08191},
  doi          = {10.48550/ARXIV.2510.08191},
  eprinttype   = {arXiv},
  eprint       = {2510.08191},
  bibsource    = {dblp computer science bibliography, https://dblp.org}
}

\section*{Appendix Overview}

\begin{itemize}
    \item Section A: Quantization loss
    \item Section B: Implementation details
    \item Section C: Computational cost
    \item Section D: Generator composition analysis
    \item Section E: Additional evaluation results
    \item Section F: LLM prompts
    \item Section G: Experience library case
\end{itemize}

\appendix

\section{Quantization Loss}
\label{apx:quantization-loss}

\subsection{Problem Formulation}

Given a weight matrix $\mathbf{W} \in \mathbb{R}^{m \times n}$, the goal of quantization is to find a quantized weight matrix $\mathbf{Q}$ that minimizes the reconstruction error under the constraint that each element of $\mathbf{Q}$ must belong to a discrete set of quantization levels.

\subsection{Hessian-Weighted Loss Function}

The quantization loss for each layer is computed as a Hessian-weighted mean squared error:

\begin{equation}
\mathcal{L} = \frac{1}{N} \sum_{i=1}^{n} \sum_{j=1}^{m} \frac{(W_{ji} - Q_{ji})^2}{2 \cdot [\mathbf{H}^{-1}]_{ii}}
\label{eq:gptq_loss}
\end{equation}

where:
\begin{itemize}
    \item $\mathbf{W} \in \mathbb{R}^{m \times n}$ denotes the original weight matrix with $m$ output features and $n$ input features,
    \item $\mathbf{Q} \in \mathbb{R}^{m \times n}$ denotes the quantized weight matrix,
    \item $\mathbf{H} \in \mathbb{R}^{n \times n}$ denotes the Hessian matrix of the loss function with respect to the weights,
    \item $[\mathbf{H}^{-1}]_{ii}$ denotes the $i$-th diagonal element of the inverse Hessian matrix,
    \item $N$ denotes the total number of calibration samples.
\end{itemize}

\subsection{Per-Element Loss Computation}

Following the GPTQ algorithm~\citep{frantar2023gptq}, the loss is accumulated column-by-column during the greedy quantization process:

\begin{equation}
\mathcal{L}_{ji} = \frac{(W_{ji} - Q_{ji})^2}{2 \cdot [\mathbf{H}^{-1}]_{ii}}
\label{eq:per_element_loss}
\end{equation}

The total loss for a module is then computed as:

\begin{equation}
\mathcal{L}_{\text{module}} = \frac{1}{N} \sum_{j=1}^{m} \sum_{i=1}^{n} \mathcal{L}_{ji}
\label{eq:module_loss}
\end{equation}

\subsection{Quantization Constraint}

Each quantized weight $Q_{ji}$ is obtained via a quantize-dequantize procedure.
The quantization step maps a floating-point weight to a discrete integer:

\begin{equation}
q_{ji} = \text{clamp}\left(\left\lfloor \frac{W_{ji}}{s} \right\rceil + z,\ 0,\ 2^b - 1\right)
\label{eq:quantize}
\end{equation}

and the dequantization step maps the integer back to a floating-point representation:

\begin{equation}
Q_{ji} \in \left\{ s \cdot (q_{ji} - z) \mid q_{ji} \in \{0, 1, \ldots, 2^b - 1\} \right\}
\label{eq:dequantize}
\end{equation}

where:
\begin{itemize}
    \item $b$ denotes the number of quantization bits (e.g., $b=8$ for 8-bit quantization),
    \item $s \in \mathbb{R}^+$ denotes the scaling factor,
    \item $z \in \mathbb{Z}$ denotes the zero-point offset.
    \item $\lfloor \cdot \rceil$ denotes rounding to the nearest integer,
    \item $\text{clamp}(x,\ 0,\ 2^b-1)$ clips $x$ to the range $[0,\ 2^b-1]$.
\end{itemize}

\subsection{Group-wise Quantization}

When group-wise quantization is employed with group size $g$, the scaling factor $s$ and zero-point $z$ are shared among weights within the same group:

\begin{equation}
\mathbf{W}^{(k)} \in \mathbb{R}^{m \times g} \rightarrow \{s_k, z_k\}, \quad k = 1, \ldots, \lceil n/g \rceil
\label{eq:group_quant}
\end{equation}

\subsection{Interpretation}

The Hessian-weighted loss in Equation~\ref{eq:gptq_loss} can be interpreted 
as a second-order Taylor approximation of the impact of weight quantization 
on the layer-output reconstruction objective. Specifically, given a perturbation 
$\delta\mathbf{w} = \mathbf{Q} - \mathbf{W}$ introduced by quantization, 
the change in the reconstruction objective can be approximated as:

\begin{equation}
\delta\mathcal{L} \approx \delta\mathbf{w}^\top \mathbf{g} + 
\frac{1}{2}\delta\mathbf{w}^\top \mathbf{H}\, \delta\mathbf{w}
\label{eq:taylor}
\end{equation}

where $\mathbf{g} = \nabla_{\mathbf{w}}\mathcal{L}$ denotes the gradient 
and $\mathbf{H} = \nabla^2_{\mathbf{w}}\mathcal{L}$ denotes the Hessian 
of the loss with respect to the weights. For the layer-output reconstruction objective, the unquantized weights have zero reconstruction error, so the gradient vanishes at this reference point and Equation~\ref{eq:taylor} reduces to:

\begin{equation}
\delta\mathcal{L} \approx \frac{1}{2}\delta\mathbf{w}^\top 
\mathbf{H}\, \delta\mathbf{w}
\label{eq:taylor_simplified}
\end{equation}

Under the assumption that the Hessian is diagonal, 
Equation~\ref{eq:taylor_simplified} further simplifies to a sum over 
individual weight perturbations:

\begin{equation}
\delta\mathcal{L} \approx \frac{1}{2} \sum_{i} H_{ii} \cdot (\delta w_i)^2
\label{eq:taylor_diag}
\end{equation}

Under this diagonal approximation, the per-element loss in Equation~\ref{eq:per_element_loss} has the same form, 
where each quantization error $(W_{ji} - Q_{ji})^2$ is weighted by 
$H_{ii}$, or equivalently divided by $[\mathbf{H}^{-1}]_{ii}$ in the 
optimal weight update formulation of GPTQ~\citep{frantar2023gptq}.

The diagonal elements of $\mathbf{H}^{-1}$ serve as importance weights, 
where \textit{smaller} values indicate that the corresponding weights are 
more sensitive to quantization errors, as the loss contribution is 
inversely proportional to $[\mathbf{H}^{-1}]_{ii}$.

In the special case where the Hessian information is not available (failsafe mode), the loss reduces to the standard mean squared error:

\begin{equation}
\mathcal{L}_{\text{MSE}} = \frac{1}{m \cdot n} \sum_{j=1}^{m} \sum_{i=1}^{n} (W_{ji} - Q_{ji})^2
\label{eq:mse_loss}
\end{equation}

\section{Implementation Details}
\label{apx:implementation-details}

\subsection{Calibration Data Source.} We utilize the NuminaMath-1.5 dataset as our seed calibration source. This choice is motivated by two key factors: (1) Mathematical reasoning represents a core capability of modern LLMs, making NuminaMath-1.5 highly aligned with practical deployment scenarios; (2) Mathematical problems naturally elicit extended chain-of-thought reasoning, generating longer response sequences with rich intermediate steps. We use these extended responses to provide calibration inputs with intermediate reasoning steps.

\subsection{Quantization Configuration.} Unless otherwise stated, quantization experiments employ the GPTQ algorithm with group size 128; the quantizer-generalization experiment in \S\ref{quantizer-generalization} uses AWQ with the same group size. All compared calibration methods use 256 final calibration samples. The FAQ baseline retains its original three-candidate generation and external LLM judging procedure, and QRPE uses the same FAQ pipeline and generator with its evolved Experience Library. Candidate and calibration generation is capped at 16,384 tokens (\texttt{temperature}=0.6, \texttt{top\_k}=20, \texttt{top\_p}=0.9). For final quantization, dialogues are capped at 16,384 tokens (retaining prefixes on truncation) and packed into 8,192-token blocks. For QRPE, we use the selected configuration of $O=4, N=256, I=8$ (4 generators, 256 evolution iterations per model), determined through our hyperparameter analysis in \S\ref{hyperparam-selection}.

\subsection{Trial-Quantization Protocol.} Each reward evaluation performs a complete quantization pass of the target model using a \emph{single} calibration sample, namely the candidate answer under evaluation paired with its seed query. For GPTQ, the per-candidate Hessian is accumulated from that one sample, and the per-module formula in Appendix~\ref{apx:quantization-loss} normalizes by sample count (one per trial). In the recorded AWQ run, the trial-quantization configuration uses one sample and a maximum input length of 12,288 tokens. The reward sums the recorded internal reconstruction losses over all quantized linear modules of the model without additional token-count scaling; for identical target models, settings, and module sets, summing versus averaging across modules differs by a constant factor and preserves candidate rankings. Candidates within an iteration share the same seed query, so the comparison that drives selection is always made under a fixed query.

\subsection{Refiner Isolation.} The Refiner LLM receives only the seed query, the candidate answers produced in that iteration, their reconstruction-loss scores, and the current Experience Library. Evaluation questions and answer keys are not supplied to the Refiner during evolution. Hyperparameter selection separately uses the math/code benchmarks described in Section~\ref{hyperparam-selection}.

\subsection{Infrastructure and Evaluation.} All experiments are conducted on NVIDIA H20-3e GPUs, with each model's quantization and deployment fitting within a single GPU's memory. We leverage the SGLang~\citep{zheng2024sglang} for efficient model serving and the EvalScope~\citep{evalscope_2024} toolkit for standardized evaluation. We report averaged results over 16--32 stochastic evaluation runs per benchmark. Qwen3-8B statistical comparisons use eight independent batch means per method, each averaging 2--4 decodes (Appendix~\ref{apx:statistical-reporting}). Performance is measured using the pass@1 metric, representing the model's single-attempt success rate without multiple sampling. For each invocation of the SGLang deployment service interface, the parameters are consistently set to "temperature": 0.6, "top\_k": 20, and "top\_p": 0.9, while the Refiner calls in the supplied implementation use temperature 0.3.

\section{Computational Cost}
\label{apx:cost}

All measurements below come from the instrumented log of one complete evolution run
(the AWQ instantiation on Qwen3-8B, $O=4$, $N=256$, $I=4$; the GPTQ loop was not instrumented).
Hardware is a single node of NVIDIA H20-3e (143~GB) GPUs: four GPUs serve the generator
ensemble, one model per GPU, and four further GPUs execute the per-candidate trial
quantizations in parallel, one candidate per GPU. GPU-hours below count active compute;
the node footprint is eight GPUs held for the duration of the run.

\begin{table}[h]
\centering
\resizebox{\columnwidth}{!}{%
\begin{tabular}{l|ccc|cc}
\toprule
\textbf{Method} & \textbf{Gen.} & \textbf{Refiner} & \textbf{Trial} & \textbf{GPU-h} & \textbf{Wall} \\
 & \textbf{calls} & \textbf{calls} & \textbf{quant.} & & \textbf{clock} \\
\midrule
Quantization only & 0    & 0   & 0    & $\approx$0.9  & --- \\
\quad + FAQ     & 256  & 0   & 0    & $\approx$8.7$^{*}$ & $\approx$1.9\,h$^{*}$ \\
\quad + QRPE (AWQ) & 1024 & 512 & 1024 & \textbf{171.2} & \textbf{46.5\,h} \\
\bottomrule
\end{tabular}%
}
\caption{Reported cost components for the AWQ $O4N256I4$ run. The QRPE figure sums the evolution loop and final quantization pass ($\approx$0.9 GPU-h). $^{*}$FAQ was not separately instrumented; its generation cost is extrapolated from the measured QRPE rate of 1024 calls per 31.0 GPU-h.}
\label{tab:cost}
\end{table}

\begin{table}[h]
\centering
\resizebox{\columnwidth}{!}{%
\begin{tabular}{l|ccc}
\toprule
\textbf{Stage} & \textbf{Wall clock} & \textbf{GPU-h} & \textbf{Share} \\
\midrule
Generation (rollout)      & 7.74\,h  & 31.0  & 18\% \\
\textbf{Trial quantization} & \textbf{34.82\,h} & \textbf{139.3} & \textbf{82\%} \\
Refiner (external API)    & 3.76\,h  & 0     & --- \\
\midrule
Total (evolution)         & 46.48\,h & 170.3 & 100\% \\
\bottomrule
\end{tabular}%
}
\caption{Cost decomposition of the QRPE evolution loop over 256 iterations. Per-iteration medians: generation 57.5\,s, trial quantization 465.7\,s, Refiner 52.9\,s. The Refiner runs on a hosted API and consumes no local GPU.}
\label{tab:cost-breakdown}
\end{table}

\textbf{Where the cost goes.} Trial quantization accounts for 82\% of recorded evolution GPU-hours. Its count
scales as $O\!\times\!N$, as does the number of generator calls, while the Refiner is invoked
$2N$ times (once for semantic-advantage extraction and once for the library update). Holding model sizes, sequence lengths, and per-call costs fixed, the candidate-generation and trial-quantization costs scale approximately with $O\times N$, with an additional Refiner term linear in $N$.

\textbf{Amortization.} The evolution loop is executed once per target model. The resulting
Experience Library is reused across target bit-widths: the same library produces the INT4
and the INT8 calibration sets reported in Table~\ref{tab:main_results}. Reusing a library avoids rerunning evolution, but generating a new calibration set, when needed, still incurs cost. Reusing an already generated calibration set requires only the final quantization pass ($\approx$0.9 GPU-h). QRPE adds no inference-time overhead.

\section{Generator Composition Analysis}
\label{apx:generator-composition-analysis}

\begin{table}[t]
\centering
{%
\renewcommand{\arraystretch}{1.2}
\begin{tabular}{ccc|l|c|c}
\toprule
\textbf{O} & \textbf{N} & \textbf{I} & \textbf{Select Model} & \textbf{\#W} & \textbf{Avg} \\
\midrule


4 & 256 & 8 & 8, 14, 32, 30    & 8 & \textbf{73.08} \\
4 & 64  & 8 & 0.6, 1.7, 4, 8   & 8 & 72.04 \\
4 & 128 & 8 & 0.6, 1.7, 4, 8   & 8 & 72.10 \\
4 & 256 & 8 & 0.6, 1.7, 4, 8   & 8 & 72.22 \\
4 & 64  & 8 & 8, 8, 8, 8       & 8 & 72.37 \\
4 & 128 & 8 & 8, 8, 8, 8       & 8 & 72.24 \\
4 & 256 & 8 & 8, 8, 8, 8       & 8 & \underline{72.45} \\

\midrule


4 & 256 & 8 & 8, 14, 32, 30    & 4 & \textbf{71.53} \\
4 & 64  & 8 & 0.6, 1.7, 4, 8   & 4 & 69.18 \\
4 & 128 & 8 & 0.6, 1.7, 4, 8   & 4 & 69.92 \\
4 & 256 & 8 & 0.6, 1.7, 4, 8   & 4 & 69.79 \\
4 & 64  & 8 & 8, 8, 8, 8       & 4 & 69.36 \\
4 & 128 & 8 & 8, 8, 8, 8       & 4 & 69.61 \\
4 & 256 & 8 & 8, 8, 8, 8       & 4 & \underline{70.06} \\

\bottomrule
\end{tabular}%
}
\caption{Comparison of generator configurations on Qwen3-8B 
under INT4 and INT8 quantization. \textbf{Bold} denotes the best value per column within each bit-width group. Underlined \underline{values} denote the second-best.}
\label{tab:ablation}
\end{table}

The core of QRPE lies in using a Homologous Generator Ensemble $\mathcal{G}$ to elicit diverse and quantization-sensitive activations. To verify the impact of the ensemble's reasoning capability on the final calibration quality, we compare three distinct configurations on the Qwen3-8B target model:
\begin{enumerate}
    \item Stronger-Homologous (S-Hom): $\{8B, 14B, 32B, 30B\text{-}A3B\}$, incorporating models with higher parameter counts and stronger reasoning logic.
    \item Weaker-Homologous (W-Hom): $\{0.6B, 1.7B, 4B, 8B\}$, consisting of smaller, less capable models.
    \item Self-Homogeneous (Self-Hom): $\{8B, 8B, 8B, 8B\}$, using the target model itself for stochastic candidate generation.
\end{enumerate}
The results are summarized in Table~\ref{tab:ablation}, providing several key insights into the "teacher-student" dynamics in prompt evolution.

\subsection{Stronger Homologous Generators}
As shown in Table~\ref{tab:ablation}, at $N=256$ the Stronger-Homogeneous configuration achieves the highest average at both target bit-widths. Specifically, in the INT8 setting, it reaches an average score of 73.08, exceeding the weaker ensemble (72.22). 
One possible explanation for this average-score advantage is the semantic complexity of the rollout. Larger models (e.g., 32B or 30B MoE) tend to generate more intricate chain-of-thought reasoning and diverse linguistic structures. Such responses may yield more useful calibration samples.

\subsection{Effectiveness of Self-Evolution}
A crucial observation is that the Self-Homogeneous configuration (using the model itself) ranks second by average accuracy at both bit-widths for $N=256$ (underlined in Table~\ref{tab:ablation}), outperforming the weaker homologous ensemble. For instance, at INT4 with $N=256$, the self-guided configuration achieves 70.06, whereas the ensemble with smaller models reaches 69.79.

This result has practical implications: QRPE can use the target model to generate candidate responses without requiring a stronger homologous generator. The external Qwen3-max Refiner compares these candidates using quantization feedback and updates the Experience Library, which then guides subsequent generation by the target model. This configuration provides an alternative when stronger homologous generators are unavailable.

\begin{table*}[t]
\centering
\resizebox{\textwidth}{!}{%
\begin{tabular}{ccc|l|cccc|c}
\toprule
\textbf{O} & \textbf{N} & \textbf{I} & \textbf{Select Model} & \textbf{AIME2024} & \textbf{AIME2025} & \textbf{MATH-500} & \textbf{LiveCodeBench} & \textbf{Avg} \\
\midrule
\multicolumn{4}{c|}{BF16} & 76.67 & 72.50 & 94.25 & 55.69 & 74.78 \\
\midrule
3 & 64  & 4 & 8, 32, 30           & 70.94          & 64.69          & 94.29          & 51.87          & 70.45 \\
3 & 128 & 4 & 8, 32, 30           & 70.00          & 61.36          & 93.90          & 51.42          & 69.17 \\
3 & 256 & 4 & 8, 32, 30           & 70.00          & 59.90          & 94.17          & 50.84          & 68.73 \\
4 & 64  & 4 & 8, 14, 32, 30       & 71.67          & \textbf{66.15} & 94.00          & 51.54          & 70.84 \\
5 & 64  & 4 & 4, 8, 14, 32, 30    & 70.11          & 61.78          & 94.05          & 50.47          & 69.10 \\
5 & 128 & 4 & 4, 8, 14, 32, 30    & 69.38          & 61.77          & 94.10          & 50.77          & 69.00 \\
5 & 256 & 4 & 4, 8, 14, 32, 30    & 70.63          & 64.16          & 94.15          & 51.16          & 70.02 \\
\midrule
3 & 64  & 8 & 8, 32, 30           & 68.96          & 59.58          & \textbf{94.40} & 51.58          & 68.63 \\
3 & 128 & 8 & 8, 32, 30           & 71.04          & 63.13          & 93.94          & 52.13          & 70.06 \\
3 & 256 & 8 & 8, 32, 30           & 71.46          & 60.63          & 93.98          & 50.36          & 69.10 \\
4 & 64  & 8 & 8, 14, 32, 30       & 70.83          & 61.14          & 94.29          & 51.76          & 69.51 \\
4 & 128 & 8 & 8, 14, 32, 30       & 72.81          & 62.64          & 93.78          & 50.84          & 70.02 \\
\rowcolor{blue!20}4 & 256 & 8 & 8, 14, 32, 30       & \textbf{73.09} & 66.07          & 94.16          & \textbf{52.80} & \textbf{71.53} \\
5 & 64  & 8 & 4, 8, 14, 32, 30    & 70.52          & 63.65          & 94.06          & 51.56          & 69.95 \\
5 & 128 & 8 & 4, 8, 14, 32, 30    & 71.67          & 63.10          & 94.39          & 51.99          & 70.29 \\
5 & 256 & 8 & 4, 8, 14, 32, 30    & 70.21          & 64.48          & 94.21          & 51.65          & 70.14 \\
\bottomrule
\end{tabular}%
}
\caption{Full per-dataset breakdown of Table~\ref{tab:scaling-int4} (INT4).}
\label{apx-tab:scaling-int4}
\end{table*}

\begin{table*}[t]
\centering
\resizebox{\textwidth}{!}{%
\begin{tabular}{ccc|l|cccc|c}
\toprule
\textbf{O} & \textbf{N} & \textbf{I} & \textbf{Select Model} & \textbf{AIME2024} & \textbf{AIME2025} & \textbf{MATH-500} & \textbf{LiveCodeBench} & \textbf{Avg} \\
\midrule
\multicolumn{4}{c|}{BF16} & 76.67 & 72.50 & 94.25 & 55.69 & 74.78 \\
\midrule
3 & 64  & 4 & 8, 32, 30           & \textbf{75.52}& 65.00& 94.29& 55.03& 72.46
\\
3 & 128 & 4 & 8, 32, 30           & 74.90& 67.91& 94.32& 54.57& 72.92
\\
3 & 256 & 4 & 8, 32, 30           & 74.48& 65.32& 94.14& 55.11& 72.26
\\
4 & 64  & 4 & 8, 14, 32, 30       & 73.75& 66.67& 94.27& 54.96& 72.41
\\
5 & 64  & 4 & 4, 8, 14, 32, 30    & 74.17& 67.50& 94.30& 54.92& 72.72
\\
5 & 128 & 4 & 4, 8, 14, 32, 30    & 75.10& 65.94& 94.30& 55.60& 72.73
\\
5 & 256 & 4 & 4, 8, 14, 32, 30    & 74.31& 66.66& 94.41& 55.37& 72.69
\\
\midrule
3 & 64  & 8 & 8, 32, 30           & 73.54& 66.87& 94.16& 54.64& 72.30
\\
3 & 128 & 8 & 8, 32, 30           & 73.13& 67.92& 94.18& 54.94& 72.54
\\
3 & 256 & 8 & 8, 32, 30           & 74.27& 66.67& 94.10& 55.39& 72.61
\\
4 & 64  & 8 & 8, 14, 32, 30       & 74.06& 66.46& 94.28& \textbf{55.65}& 72.61
\\
4 & 128 & 8 & 8, 14, 32, 30       & 74.76& 66.90& 94.25& 55.13& 72.76
\\
\rowcolor{blue!20}4 & 256 & 8 & 8, 14, 32, 30       & 75.14& \textbf{68.33}& 93.95& 54.92& \textbf{73.08}
\\
5 & 64  & 8 & 4, 8, 14, 32, 30    & 75.10& 66.35& 94.28& 55.30& 72.76
\\
5 & 128 & 8 & 4, 8, 14, 32, 30    & 74.27& 67.08& \textbf{94.45}& 54.70& 72.62
\\
5 & 256 & 8 & 4, 8, 14, 32, 30    & 74.27& 68.02& 94.33& 54.68& 72.82\\
\bottomrule
\end{tabular}%
}
\caption{Full per-dataset breakdown of Table~\ref{tab:scaing-int8} (INT8).}
\label{apx-tab:scaing-int8}
\end{table*}

\subsection{Weaker Homologous Generators}
Conversely, at $N=256$ the Weaker-Homogeneous configuration yields the lowest average at both target bit-widths. We hypothesize that generators with significantly lower reasoning capabilities (e.g., 0.6B or 1.7B) produce repetitive, simplistic, or logically flawed responses. Under this hypothesis, such samples may provide less informative calibration data for the 8B target.

In summary, the ablation study motivates two practical choices for the evaluated QRPE settings:
\begin{enumerate}
    \item Prioritize Strength: Use stronger homologous generators when their additional cost is acceptable; they obtain the highest averages at $N=256$ in our comparison.
    \item Self-Generation: When stronger peers are unavailable, use the target model for rollout while retaining the external Refiner.
\end{enumerate}

\begin{table}[t]
\centering
{%
\renewcommand{\arraystretch}{1.2}
\begin{tabular}{ccc|l|c}
\toprule
\textbf{O} & \textbf{N} & \textbf{I} & \textbf{Select Model} & \textbf{Avg} \\
\midrule
\multicolumn{4}{c|}{BF16} & 74.78 \\
\midrule
3 & 64  & 4 & 8, 32, 30           & 70.45 \\
3 & 128 & 4 & 8, 32, 30           & 69.17 \\
3 & 256 & 4 & 8, 32, 30           & 68.73 \\
4 & 64  & 4 & 8, 14, 32, 30       & 70.84 \\
5 & 64  & 4 & 4, 8, 14, 32, 30    & 69.10 \\
5 & 128 & 4 & 4, 8, 14, 32, 30    & 69.00 \\
5 & 256 & 4 & 4, 8, 14, 32, 30    & 70.02 \\
\midrule
3 & 64  & 8 & 8, 32, 30           & 68.63 \\
3 & 128 & 8 & 8, 32, 30           & 70.06 \\
3 & 256 & 8 & 8, 32, 30           & 69.10 \\
4 & 64  & 8 & 8, 14, 32, 30       & 69.51 \\
4 & 128 & 8 & 8, 14, 32, 30       & 70.02 \\
\rowcolor{blue!20}4 & 256 & 8 & 8, 14, 32, 30       & \textbf{71.53} \\
5 & 64  & 8 & 4, 8, 14, 32, 30    & 69.95 \\
5 & 128 & 8 & 4, 8, 14, 32, 30    & 70.29 \\
5 & 256 & 8 & 4, 8, 14, 32, 30    & 70.14 \\
\bottomrule
\end{tabular}%
}
\caption{Hyperparameter analysis on Qwen3-8B quantized to 4-bit. 
The BF16 row serves as the full-precision baseline. 
The best value in each column is shown in \textbf{bold}, 
and the best overall configuration is highlighted in \colorbox{blue!20}{blue}. Per-dataset results are reported in Table~\ref{apx-tab:scaling-int4}.}
\label{tab:scaling-int4}
\end{table}

\begin{table}[t]
\centering
{%
\renewcommand{\arraystretch}{1.2}
\begin{tabular}{ccc|l|c}
\toprule
\textbf{O} & \textbf{N} & \textbf{I} & \textbf{Select Model} & \textbf{Avg} \\
\midrule
\multicolumn{4}{c|}{BF16} & 74.78 \\
\midrule
3 & 64  & 4 & 8, 32, 30           & 72.46
\\
3 & 128 & 4 & 8, 32, 30           & 72.92
\\
3 & 256 & 4 & 8, 32, 30           & 72.26
\\
4 & 64  & 4 & 8, 14, 32, 30       & 72.41
\\
5 & 64  & 4 & 4, 8, 14, 32, 30    & 72.72
\\
5 & 128 & 4 & 4, 8, 14, 32, 30    & 72.73
\\
5 & 256 & 4 & 4, 8, 14, 32, 30    & 72.69
\\
\midrule
3 & 64  & 8 & 8, 32, 30           & 72.30
\\
3 & 128 & 8 & 8, 32, 30           & 72.54
\\
3 & 256 & 8 & 8, 32, 30           & 72.61
\\
4 & 64  & 8 & 8, 14, 32, 30       & 72.61
\\
4 & 128 & 8 & 8, 14, 32, 30       & 72.76
\\
\rowcolor{blue!20}4 & 256 & 8 & 8, 14, 32, 30       & \textbf{73.08}
\\
5 & 64  & 8 & 4, 8, 14, 32, 30    & 72.76
\\
5 & 128 & 8 & 4, 8, 14, 32, 30    & 72.62
\\
5 & 256 & 8 & 4, 8, 14, 32, 30    & 72.82\\
\bottomrule
\end{tabular}%
}
\caption{Hyperparameter analysis on Qwen3-8B quantized to 8-bit. Per-dataset results are reported in Table~\ref{apx-tab:scaing-int8}.}
\label{tab:scaing-int8}
\end{table}

\section{Additional Evaluation Results}
\label{apx:additional-results}

\subsection{Statistical Reporting}
\label{apx:statistical-reporting}

Table~\ref{tab:statistical-summary} reports the Qwen3-8B QRPE--FAQ comparisons using eight independent evaluation-batch means per method. Each batch averages 2--4 stochastic decodes, and the reported $\pm$ values are standard deviations across the eight batch means. Bootstrap confidence intervals refer to the accuracy difference $\Delta=\mathrm{QRPE}-\mathrm{FAQ}$; Welch tests use the batch means as the statistical units. Following Holm correction, differences remain significant on four of five benchmarks at INT4 and three of five at INT8.

\begin{table*}[t]
\centering
\small
\setlength{\tabcolsep}{5pt}
\begin{tabular}{lcccccc}
\toprule
Setting & QRPE & FAQ & $\Delta$ & 95\% CI & Welch $p$ & Holm count \\
\midrule
GPTQ INT4 & $86.890\pm0.108$ & $86.274\pm0.207$ & 0.616 & $[0.462,0.762]$ & $<0.001$ & 4/5 \\
GPTQ INT8 & $88.184\pm0.107$ & $87.795\pm0.190$ & 0.389 & $[0.241,0.521]$ & $<0.001$ & 3/5 \\
\bottomrule
\end{tabular}
\caption{Qwen3-8B statistical summary (mean $\pm$ SD). Scores, standard deviations, and differences are in accuracy points. $n=8$ batch means per method; each batch contains 2--4 stochastic decodes. Holm count denotes the number of benchmarks with significant differences after correction.}
\label{tab:statistical-summary}
\end{table*}

\subsection{Reverse-Reward Control}
\label{apx:reverse-reward}

For Qwen3-8B with AWQ INT4, the reverse-reward control treats the highest-reconstruction-loss candidate as the Best Candidate, with the remaining pipeline unchanged. Table~\ref{tab:reverse-reward} reports an average accuracy of 86.52, compared with 86.98 for standard QRPE and 86.42 for random ranking. Standard QRPE is higher by 0.46 and 0.56 points, respectively. These results support using lower reconstruction loss to guide candidate preference in this setting.
\begin{table}[t]
\centering
\small
\begin{tabular}{@{}lr@{}}
\toprule
AWQ INT4 feedback & Avg. accuracy (\%) \\
\midrule
Random ranking & 86.42 \\
Reverse reward & 86.52 \\
QRPE & \textbf{86.98} \\
\bottomrule
\end{tabular}
\caption{Reward-direction control on Qwen3-8B,
averaged over the five main benchmarks.
Reverse reward prefers the highest-loss candidate;
QRPE prefers the lowest-loss candidate.}
\label{tab:reverse-reward}
\end{table}

\subsection{Component Ablations and Direct Candidate Selection}
\label{apx:component-ablations}

Table~\ref{tab:component-ablations} reports the full five-benchmark breakdown for the Qwen3-8B GPTQ component ablations and direct low-loss candidate selection controls summarized in Section~\ref{quantizer-generalization}. All controls share the same seed queries, homologous generator ensemble ($O=4$), iteration count ($N=256$), reward bit-width ($I=8$), final calibration sample budget (256 samples), quantization settings, and evaluation protocol; the newly added controls (\emph{no-lib}, \emph{no-ref}, and \emph{Direct selection}) average eight stochastic evaluations per benchmark.

\begin{table*}[t]
\centering
\small
\resizebox{\textwidth}{!}{%
\begin{tabular}{ll|ccccc|c}
\toprule
\textbf{Bits} & \textbf{Method} & \textbf{Arc\_E} & \textbf{Arc\_C} & \textbf{HellaS} & \textbf{WinoG} & \textbf{PiQA} & \textbf{Avg} \\
\midrule
\multirow{6}{*}{GPTQ INT4}
 & FAQ              & 94.19 & 93.17 & 75.93 & 79.40 & 88.68 & 86.27 \\
 & Random reward    & 94.23 & 93.00 & 77.06 & 79.64 & 89.39 & 86.66 \\
 & no-ref           & 94.15 & 92.88 & 76.33 & 79.64 & 88.60 & 86.32 \\
 & no-lib           & 94.34 & 92.75 & \textbf{77.12} & 79.24 & 88.74 & 86.44 \\
 & Direct selection & \textbf{94.56} & 93.14 & 76.52 & 79.01 & 89.25 & 86.50 \\
 & \cellcolor{gray!20}QRPE & \cellcolor{gray!20}94.49 & \cellcolor{gray!20}\textbf{93.43} & \cellcolor{gray!20}77.00 & \cellcolor{gray!20}\textbf{79.87} & \cellcolor{gray!20}\textbf{89.66} & \cellcolor{gray!20}\textbf{86.89} \\
\midrule
\multirow{6}{*}{GPTQ INT8}
 & FAQ              & 94.44 & 93.87 & 78.84 & 81.65 & 90.18 & 87.80 \\
 & Random reward    & 94.23 & 93.60 & 78.28 & 81.14 & 89.23 & 87.30 \\
 & no-ref           & 94.34 & 93.64 & 78.56 & 81.57 & 89.31 & 87.48 \\
 & no-lib           & 94.42 & 93.60 & 78.36 & 81.38 & 89.72 & 87.50 \\
 & Direct selection & 94.51 & 93.84 & 78.63 & 81.53 & 89.94 & 87.69 \\
 & \cellcolor{gray!20}QRPE & \cellcolor{gray!20}\textbf{94.57} & \cellcolor{gray!20}\textbf{94.28} & \cellcolor{gray!20}\textbf{79.17} & \cellcolor{gray!20}\textbf{82.64} & \cellcolor{gray!20}\textbf{90.26} & \cellcolor{gray!20}\textbf{88.18} \\
\bottomrule
\end{tabular}%
}
\caption{Component ablations and direct low-loss candidate selection on Qwen3-8B with GPTQ (accuracy, \%). \emph{no-lib} retains semantic extraction (first Refiner call) without library accumulation; \emph{no-ref} skips both Refiner calls and passes the lowest-loss answer directly; \emph{Direct selection} places the 256 lowest-loss query-answer pairs directly into the final calibration set without Refiner calls or FAQ regeneration. \textbf{Bold} marks the best value per column within each bit-width.}
\label{tab:component-ablations}
\end{table*}

\section{LLM Prompts}
\label{apx:llm-prompts}

We employ the Qwen3-max model as our Refiner LLM, with the prompts for~\ref{subsec:step-3} and~\ref{subsec:step-4} presented below.

\begin{tcolorbox}[breakable,colback=gray!5,colframe=gray!50,title=Prompt for~\ref{subsec:step-3}: Semantic Advantage Extraction, sharp corners]

\# ROLE:

You are a top computational linguist specializing in analyzing the impact of text on neural network activations.

\# CONTEXT:

Your task is to evaluate a set of different answers to the same question. High-quality answers can maximize the activation distribution of the model, which is generally positively correlated with lexical rarity, syntactic complexity, logical depth, and information density.  

In this task, we use a quantitative score ('score) to measure its potential — **the lower the score, the better the answer performs as calibration data**.

\# INPUT:

1. **[Query]:** \{\{query\}\}

2. **[List of Answers and their computed scores]:**

\{\{answers\_json\}\}

\# TASK:

1. **Evaluation and Ranking:** Carefully analyze the quality of each Answer (based on vocabulary, syntax, logic, and information density). Then, based on the score 
\label{prompt-for-step-3}
(**lower scores are better**), assess its potential as quantization calibration data, and rank this set of Answers from **highest potential to lowest potential**.

2. **Semantic Advantage Extraction:**

    - Select **the top-ranked (best Answer)** and **the lowest-ranked (worst Answer)**.
    
    - Perform a detailed comparison and analysis: Explain why the successful answer is better than the unsuccessful one. What key decisions or strategies led to this difference? Produce a natural-language "semantic advantage" text ('A\_text') that can be used to optimize future answering strategies.
    
A\_text:

\end{tcolorbox}

\begin{tcolorbox}[breakable,colback=gray!5,colframe=gray!50,title=Prompt for~\ref{subsec:step-4}: Experience Library Evolution, sharp corners]

\# ROLE:

You are a top-tier AI strategy expert, akin to a senior programmer maintaining a codebase, responsible for iterating and optimizing an Experience Library that guides AI behavior. Your core objectives are to keep the library concise, non-redundant, generalizable, and actionable.

\# PRINCIPLES (Maintenance Guidelines):

1.  **Merge Similar Entries:** If a new lesson is similar to an existing experience, merge them and distill a more general rule.

2.  **Revise Existing Entries:** If a new lesson improves or corrects an existing experience, modify that entry directly.

3.  **Add Necessary New Entries:** If a new lesson is entirely new and valuable, add it as a new experience.

4.  **Delete Outdated Entries:** (If applicable) If the new lesson shows that an existing experience is wrong, remove it.

5.  **Maintain Brevity:** The final Experience Library must not contain any duplicate or contradictory content, and the total number of experience entries must not exceed 10.

\# INPUT:

1.  **[Current Experience Library (E\_current)]:**

\{\{E\_current\}\}

2.  **[Newly Discovered Lesson (A\_text)]:**

\{\{A\_text\}\}
\label{prompt-for-step-4}
\# TASK:

Your task is to use the “Newly Discovered Lesson” and follow the above Maintenance Guidelines to iterate on the “Current Experience Library” and output a **complete, standalone, optimized new version 'E\_new'**. 'E\_new' will fully replace the previous version in the next round.

Make sure the newly generated Experience Library does not contain overly obscure words, and that the sentences remain smooth and unambiguous.

Produce your output strictly in the following format, without any additional conversation or explanation:

\texttt{\textless}THOUGHT\texttt{\textgreater}

Show your step-by-step thought process here:

1. Analyze the core idea(s) in A\_text.

2. Compare A\_text with each entry in E\_current.

3. Decide which operation to take (merge, revise, add, or no action).

4. Draft the final new version of the Experience Library and verify it meets all principles.

\texttt{\textless}/THOUGHT\texttt{\textgreater}

\texttt{\textless}FINAL\_EXPERIENCE\_LIBRARY\texttt{\textgreater}

1. [Optimized first experience]

2. [Optimized second experience]

\dots

n. (If applicable)[New or revised experience derived from A\_text]

\texttt{\textless}/FINAL\_EXPERIENCE\_LIBRARY\texttt{\textgreater}

\end{tcolorbox}

\section{Experience Library Case}
\label{apx:experience-library-case}

Here we present the final contents of the Experience Library in the QRPE algorithm.

\begin{tcolorbox}[breakable,colback=gray!5,colframe=gray!50,title=Experience Library of Qwen3-8B for QRPE O4N256I8, sharp corners]

1. In geometric and kinematic problems, anchor reasoning in direct physical or geometric correspondence (e.g., rolling without slipping implies path length equals rotations times base circumference) to derive minimal, exact equations. Immediately fix the configuration using explicit constraints to set scale and orientation unambiguously, choosing coordinates aligned with intrinsic symmetries. Decompose complex figures into additive components (areas, vectors) to simplify analysis. Avoid introducing extraneous parameters or hidden periodicities not implied by the problem statement—treat explicit event descriptions (e.g., “first returns after 17 rotations”) as literal, single-cycle conditions. Validate assumptions through direct computation, use early symbolic simplifications, prioritize elementary axioms, and assert exact values when justified.\par

2. In problems blending discrete and geometric constraints, identify robust invariants—especially parity or modular conditions—that yield sharp numerical bounds or contradictions (e.g., requiring a sum to be even yet exceed a fixed total). Use these invariants to derive global obstructions before constructing solutions. Crucially, re-evaluate whether the same invariant produces a contradiction when problem parameters change (e.g., board size); avoid overgeneralizing conclusions across instances where the quantitative balance of the invariant shifts. Anchor reasoning in algebraic consequences of integrality or discreteness, not in continuous representations.\par

3. In mathematical problem-solving, begin by probing minimal concrete cases to uncover hidden recursive or constructive patterns, then immediately reformulate the problem using the simplest true representation—such as parity classes, modular relations, algebraic identities (e.g., $(-1)^{|i-j|} = (-1)^{i+j}$), or canonical number-theoretic forms. Crucially, treat all given equations and constraints as literal and complete; do not assume typos or invent unstated conditions (e.g., initial values). Translate observed regularities into necessary and sufficient symbolic conditions, and build a tight, 
\label{prompt-for-qwen3-8b-1}
inductive or direct proof that establishes correctness and optimality simultaneously. Recast the problem into its most revealing framework (e.g., factored products, squared sums, residue systems) and prioritize transformations that collapse complexity over brute-force computation.\par

4. For combinatorial problems, translate constraints into their exact structural implications as early as possible—such as recognizing that a strict ordering condition enforces a rooted tree—and immediately map the problem to the corresponding canonical model or counting formula. Validate with minimal cases (e.g., $n=2,3$) and avoid overgeneralizing into irrelevant classes. Use explicit constructions when the structure is clear; otherwise, prefer global contradiction arguments.\par

5. For problems requiring construction of maximal or optimal discrete configurations, begin by proposing a candidate solution guided by symmetry or geometric naturalness (e.g., midpoints or centroids). Decompose the problem by verifying feasibility, isolating critical boundaries, and analyzing objective behavior. Partition verification into essential interaction categories, validate with representative cases, and provide a decisive maximality argument showing any extension violates constraints.\par

6. In problems requiring enumeration of solutions under explicit constraints, derive a complete set of necessary and sufficient symbolic conditions first, then use them to restrict the candidate space to only viable options. Validate each candidate only once against the original constraints, avoiding repetitive checks or redundant intermediate verifications. Preserve exact expressions throughout and confirm correctness through minimal, decisive comparisons—not exhaustive re-evaluation.\par

7. In constrained inequality or optimization problems, first recognize and exploit structural symmetries or interdependencies to reduce dimensionality through judicious variable substitution (e.g., $S = x + y$, $D = x - y$). Reformulate the objective by leveraging inherent algebraic structure—particularly quadratic forms—using discriminant analysis or vertex properties to 
\label{prompt-for-qwen3-8b-2}
derive sharp bounds. Then proceed in distinct phases: (1) global constraint synthesis, (2) aggressive pruning of infeasible regions using dominant bounds, and (3) minimal verification of remaining candidates via a single representative instance. Avoid unfocused trials, redundant algebra, or late formulation of the core objective; prioritize early abstraction that reveals the problem’s essential structure and enables a concise, globally valid optimality proof.\par

8. Deliver solutions as a single, modular, linear exposition that maximizes information density and expository efficiency: decompose the problem immediately into clean subproblems, use algebraic generalizations (e.g., $a^m \cdot a^n = a^{m+n}$) to avoid brute-force arithmetic, and work exclusively in exact symbolic form—never resorting to decimal approximations or mixed-number speculation. Eliminate all metacognitive noise (“Wait…”, “Maybe I’m wrong…”) and redundant self-verification; every sentence must either advance the deduction, clarify a transformation, or confirm a necessary condition. Structure the argument irreversibly from premise to conclusion, asserting consequences with confidence and embedding validation as concise, integrated checks—not repetitive afterthoughts.
\label{prompt-for-qwen3-8b-3}
\end{tcolorbox}

\begin{tcolorbox}[breakable,colback=gray!5,colframe=gray!50,title=Experience Library of GPT-5-Distill-llama3.1-8B-Instruct for QRPE O4N256I8, sharp corners]

1. Begin problem-solving by stating relevant general principles—including conservation laws (e.g., net displacement = total forward \ensuremath{-} total backward) and invariants—and define variables anchored to elementary, repeatable actions (e.g., “Let \(x\) = backward distance per gust”). Use strategic normalization (e.g., setting total sum to 1 in partition problems) when it preserves generality and simplifies analysis. Express aggregate effects by scaling unit behaviors linearly, then equate the resulting algebraic sum to the observed outcome to ensure physical fidelity and generalizability.
\label{prompt-for-llama3.1-8b}
2. Start by accurately parsing the problem’s mathematical and spatial structure: identify all given quantities, constraints, and conditions—including whether values are cumulative or per-step, and whether thresholds apply to totals or individuals. Maintain strict unit and type consistency, avoid unwarranted assumptions, and derive conclusions through stepwise logical reasoning. Always verify the final answer by substituting it back into the original conditions to confirm correctness.

3. When symmetry is broken or constraints must be tightly satisfied, construct solutions by focusing on extremal elements—such as maximum/minimum values, boundary points, or outlier cases—and apply balanced, pairwise, or limiting reasoning to the remaining structure to meet all conditions.

4. When confronting opaque recursive rules or iterative processes, first compute initial terms explicitly to detect empirical patterns—such as periodicity, symmetry, or invariant sums—before attempting abstract formalism. Only after observing concrete behavior should you decompose the problem symbolically or structurally. Mirror real-world measurement processes when needed (e.g., count events \ensuremath{\rightarrow} compute volume \ensuremath{\rightarrow} convert units), delay unit conversions when safe, and maintain logical continuity through natural conditional phrasing (“If… then…”), active verbs (“assume,” “infer,” “conclude”), and consistent notation.

5. Anchor reasoning in precise, domain-specific definitions and explicit user instructions. Rigorously maintain type discipline—distinguishing symbols from numeric values—and never perform arithmetic on symbolic labels unless defined by the task. Avoid conflating representation with value or violating instruction-specified mappings.

6. When a problem lacks sufficient information for a definitive conclusion, avoid asserting unverifiable claims or circular reasoning. Instead, explicitly acknowledge the missing information and pivot to providing a clear, general method for verifying the desired property—using precise definitions, 
\label{prompt-for-llama3.1-8b-2}
step-by-step criteria, and illustrative examples.

7. Model the space of possible solutions explicitly using well-defined mathematical structures—such as sets, prime factorizations, or parametric forms—and analyze their inherent constraints (e.g., cardinality, mutual exclusivity, or invariants like minimum prime exponents in GCDs) to deduce necessary outcomes. Favor this structural reasoning over brute-force enumeration, ensuring symbolic representations capture essential relationships and eliminate redundant or infeasible cases.

8. When evaluating mathematical expressions involving multiple operations (e.g., radicals and division), explicitly enumerate all validity constraints—such as nonnegative radicands, nonzero denominators, and domain restrictions—and resolve their logical conjunction. The final domain or solution set is governed by the strictest combined condition, not individual requirements in isolation. Always verify that candidate values satisfy every operational constraint simultaneously.

9. Begin responses with a correct, problem-specific transformation that reveals underlying structure—such as applying a known identity, factoring, or recognizing a telescoping pattern—to activate deep symbolic reasoning early. Avoid starting with unsimplified repetition or generic placeholders; even brief initial precision significantly improves reasoning quality and information density.

10. Ensure every claim introduces a non-trivial, falsifiable constraint that meaningfully narrows the solution space—never rely on tautologies or definitional truths. Support key assertions with concrete examples or direct verification, prioritizing specificity and discriminative power over generic restatements.

\end{tcolorbox}

\subsection{Recorded Evolution Across Iterations}
\label{apx:awq-checkpoints}

We analyze a recorded Qwen3-8B AWQ run with $O=4$, $I=4$, and $N=256$, distinct from the GPTQ $O4N256I8$ example above. All 256 logged libraries match the saved checkpoints. Across the 255 transitions between recorded libraries, the entry count increases 15 times, decreases six times, and remains unchanged 234 times; the library text changes in all 255 transitions. The library first reaches the ten-entry cap at iteration 137 and contains ten entries in 119 checkpoints. It briefly returns to nine entries at iteration 154 and reaches ten again at iteration 155. Thus, updates continue after reaching the cap, including revisions at a fixed entry count.

Table~\ref{tab:awq-checkpoints} presents five selected
checkpoints: the first recorded checkpoint, quarter-run checkpoint,
first cap-reaching state, subsequent contraction,
and final state. Each excerpt shows guidance from
the corresponding library; the rows do not track
the same rule across iterations.
The following subsection examines one update in detail.
\begin{table*}[t]
\centering
\small
\setlength{\tabcolsep}{4pt}
\renewcommand{\arraystretch}{1.1}

\begin{tabularx}{\textwidth}{@{}
    r
    r
    >{\raggedright\arraybackslash}p{0.17\textwidth}
    r
    >{\raggedright\arraybackslash}X
@{}}
\toprule
Iter. & Entries & Selection & Rule &
Recorded guidance (verbatim excerpt) \\
\midrule

1 & 1 & First recorded checkpoint & 1 &
\ldots\ explicitly resolve ambiguities with justified
assumptions, model all factors consistently\ \ldots \\
\addlinespace[3pt]

64 & 4 & Quarter-run checkpoint & 4 &
\ldots\ Instead, constructively demonstrate how each
claimed element belongs to the relevant set by chaining
together only the permitted operations, step by step.\ \ldots \\
\addlinespace[3pt]

137 & 10 & First reaches cap & 10 &
\ldots\ execute the algorithm in real time with atomic
precision: document each step, update, and output
explicitly.\ \ldots \\
\addlinespace[3pt]

154 & 9 & Post-cap contraction & 2 &
\ldots\ Embed at least two formally distinct solution
pathways (e.g., algebraic, combinatorial, geometric, or
numerical) that cross-validate the result through
independent principles.\ \ldots \\
\addlinespace[3pt]

256 & 10 & Final state & 9 &
\ldots\ In combinatorial existence or tiling problems,
prioritize global invariants---such as total counts,
parity sums, or resource budgets---over local
bookkeeping.\ \ldots \\

\bottomrule
\end{tabularx}

\caption{Selected checkpoints from a recorded
Qwen3-8B AWQ run ($O=4$, $N=256$, $I=4$).
Rule numbers are local to each checkpoint;
ellipses indicate omitted context.}
\label{tab:awq-checkpoints}
\end{table*}
\subsection{A Recorded Intermediate Update}
\label{apx:recorded-awq-update}

Table~\ref{tab:recorded-awq-update} presents iteration 2 of a recorded Qwen3-8B AWQ run with $O=4$, $I=4$, and $N=256$. The two intermediate library states agree between the log and the saved checkpoints. This run is distinct from the GPTQ $O4N256I8$ final-library example above. The case illustrates revision of the textual context used for calibration generation: new guidance is integrated into an existing entry, while earlier advice is partly retained.

The $A_{\text{text}}$ excerpt records the Refiner's interpretation of the candidate comparison. Only truncated candidate-answer prefixes are available in the log.

\begin{table*}[t]
\centering
\begin{minipage}{0.98\textwidth}
\small
\begin{tcolorbox}[colback=gray!4,colframe=gray!50,sharp corners,boxrule=0.4pt,left=5pt,right=5pt,top=4pt,bottom=4pt]
\textbf{Recorded seed query ($t=2$):} On an old receipt, it is written that there are 72 bottles of drinks, with a total price of x67.9y yuan. Due to the blurriness of the numbers at both ends, they are represented by x and y. The unit price of each drink is also unclear. Then, x=    .

\medskip
\centering
\begin{tabular}{lrrrr}
\toprule
Candidate & C1 & C2 & C3 & C4 \\
\midrule
Reconstruction loss & 2.335461 & 2.496782 & \textbf{2.222306} & 2.461103 \\
Preference & & Highest loss & \textbf{Lowest loss} & \\
\bottomrule
\end{tabular}
\end{tcolorbox}
\begin{tcolorbox}[colback=gray!4,colframe=gray!50,sharp corners,boxrule=0.4pt,left=5pt,right=5pt,top=4pt,bottom=4pt]
\textbf{Recorded $A_{\text{text}}$ (excerpt).} To optimize future responses for calibration utility, frame monetary problems as pure integer constraints early by converting decimals to whole units (e.g., cents). Immediately apply composite divisibility rules (e.g., for 72, use 8 and 9) with minimal preamble. Express digit-based conditions (like last-three-digits for 8 or digit sums for 9) directly in terms of unknowns, avoiding redundant unit explanations or repeated validations.{} [\ldots]
\end{tcolorbox}
\noindent\begin{minipage}[t]{0.485\linewidth}
\vspace{0pt}
\begin{tcolorbox}[colback=white,colframe=gray!50,sharp corners,boxrule=0.4pt,left=5pt,right=5pt,top=4pt,bottom=4pt]
\textbf{Before: $\mathcal{E}_1$ (one entry)}\par\smallskip
1. In complex reasoning tasks, explicitly resolve ambiguities with justified assumptions, model all factors consistently (e.g., taxes, markups, base values), and prioritize analytical precision and terminological clarity over verbose or speculative explanations.
\end{tcolorbox}
\end{minipage}\hfill
\begin{minipage}[t]{0.485\linewidth}
\vspace{0pt}
\begin{tcolorbox}[colback=white,colframe=gray!50,sharp corners,boxrule=0.4pt,left=5pt,right=5pt,top=4pt,bottom=4pt]
\textbf{After: $\mathcal{E}_2$ (one entry)}\par\smallskip
1. \underline{In quantitative reasoning}---\underline{especially involving money}---{\color{blue!65!black}\bfseries convert decimals to integers early (e.g., work in cents), apply composite divisibility rules directly (e.g., for 72, use rules for 8 and 9), and express digit-based constraints algebraically without redundant explanations.} Resolve ambiguities with justified assumptions, model all factors consistently, and prioritize analytical precision, terminological clarity, {\color{blue!65!black}\bfseries and algebraic concision} over narrative elaboration; {\color{blue!65!black}\bfseries every statement should reduce uncertainty or advance computation.}
\end{tcolorbox}
\end{minipage}
\smallskip
\textbf{Reading the annotations.} Blue bold text marks added guidance; underlining marks the revised task scope. The remaining text is unhighlighted. Both library entries are reproduced in full; deletions and rephrasing can be read directly from the two versions.
\end{minipage}
\caption{A recorded prompt-context update at iteration 2 of a Qwen3-8B AWQ run ($O=4,I=4,N=256$). Candidate IDs follow the logged slot order, and losses are rounded to six decimals. The update incorporates integer-unit and divisibility guidance while retaining advice on explicit assumptions and consistent modeling. An unchanged entry count therefore need not imply unchanged guidance. Colors and emphasis are editorial annotations.}
\label{tab:recorded-awq-update}
\end{table*}

\end{document}